\documentclass[11pt]{article}

\usepackage[final]{acl}

\usepackage{times}
\usepackage{xurl}
\usepackage{latexsym}
\usepackage[T1]{fontenc}
\usepackage[utf8]{inputenc}
\usepackage{microtype}
\usepackage{inconsolata}
\usepackage{tabularx}
\usepackage{booktabs}
\usepackage{todonotes}
\usepackage{stfloats}
\usepackage{booktabs}
\usepackage{array}
\usepackage{ragged2e}
\usepackage{subcaption}
\usepackage[inline]{trackchanges} % inline
\usepackage{xcolor}
\usepackage{listings}
\usepackage{placeins}
\addeditor{Elizabeth}
\addeditor{YJ}
\usepackage{tcolorbox} 

\usepackage{xspace}
\newcommand{\dataset}{\textsc{AINewsFacets}\xspace}

\usepackage{graphicx}
\usepackage{subcaption}

\title{\dataset: A Dataset of Multi-Faceted News Framing Analysis on AI Narratives}

\author{Elizabeth Palmieri\quad Yangfeng Ji \\
  Department of Computer Science \\
  University of Virginia \\
  Charlottesville, VA 22903 \\
  \texttt{\{cxm7ja, yangfeng\}}@virginia.edu \\\
  }

\begin{document}
\maketitle

\begin{abstract}
The recent ubiquity of AI has ushered in an era of both technological advancement and vast uncertainties.  Public opinion is rapidly forming as these systems become integrated into daily life.  Understanding how a topic is being discussed in the media can give insight into the rhetoric that the public is exposed to while their opinions are taking shape.  What can be particularly informative is how the author of a news story frames the article, or how the author distorts the story with their own world views.  This work presents a news framing dataset of 2,000 news articles discussing AI spanning a 21 month time frame with each article annotated along three facets: the topic, the framing dimensions, and the overall sentiment.  Through this dataset, we complete an analysis to understand how AI is being discussed and the rhetoric which the public may be exposed to.  We test the capacities of five large language models (LLMs) in a zero-shot setting in order to assess their potentials for automatic analysis.  Additionally, we fine-tune both a standard transformer baseline and several LLMs on a partitioned subset of our dataset. Our results show that models are sensitive to prompts and paradigms across the facets of our typology, further supporting that frame-detection is a nuanced task which requires research into architectures and training objectives which can accurately encompass all three facets.
  \footnote{The data will be available at \url{https://github.com/elizabethpalmieri/AINewsFacets.git}}
\end{abstract}

\section{Introduction}
\label{sec:intro}

The emergence of ChatGPT and subsequent large scale adoption of large language models into daily life has brought both technological advances and public wariness \cite{pew_ai}.  While innovation in fields such as medicine and the sciences can paint an optimistic picture, this is juxtaposed with discourse concerning large scale human replacement by AI and worst-case scenarios if this technology falls into adversarial hands.  When novel technologies are emerging, the media can play a powerful role in shaping a still forming public opinion \citep{strekalova}.  Recent work suggests that this dynamic extends to opinions on AI, showing that the frames present in the news directly affects public perception \citep{palm2025framing}.  Understanding this rhetoric is especially important in these early stages of development while public trust is still being established \citep{cobb2004public, mcclain2025ai}. 

\begin{figure*}[t] 
    \centering
    \includegraphics[width=\textwidth]{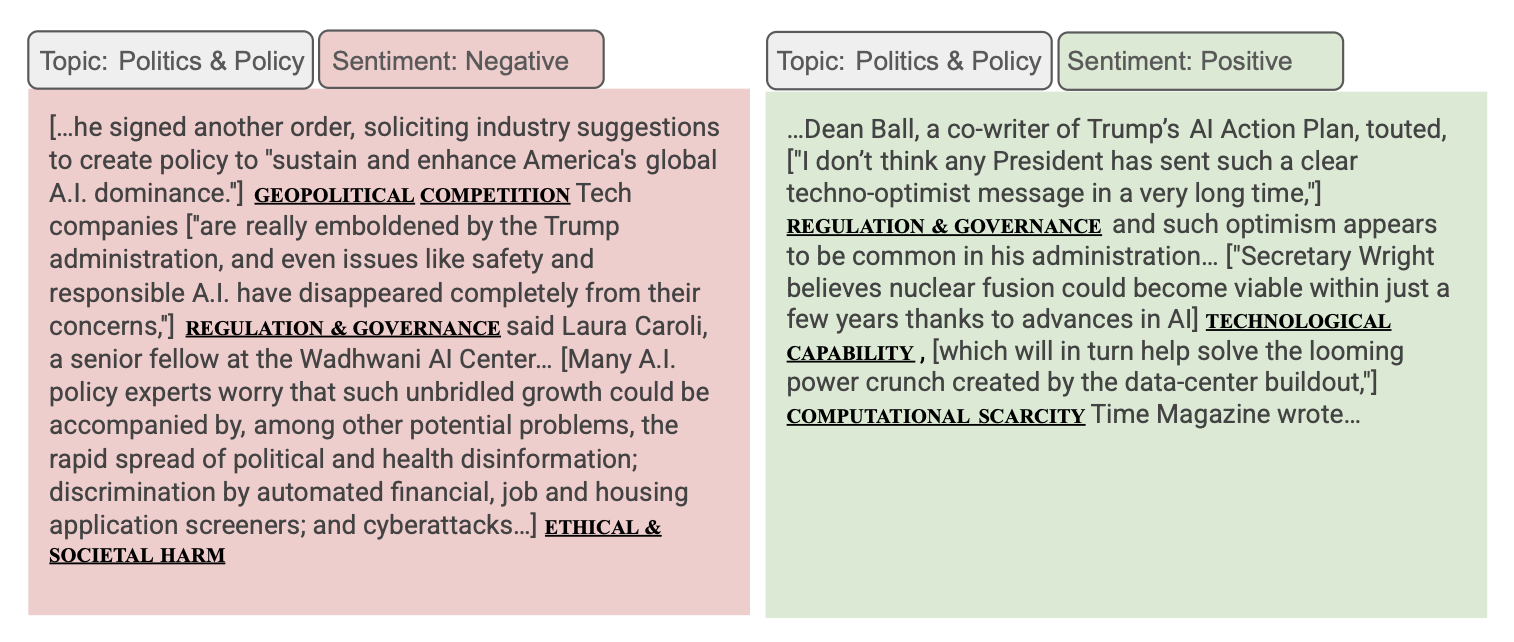}
    \caption{An example of our annotation typology on two news articles covering the same topic (\textit{Politics \& Policy}). Despite sharing a common topic, the articles convey contrasting overall sentiments (Negative vs.\ Positive) and evoke distinct framing dimensions (underlined).}
    \label{fig:frames-examples}
\end{figure*}

Framing is a foundational concept in political science and media studies.  \citet{entman} characterizes framing as the process by which an author selects ``some aspects of a perceived reality and make them more salient in a communicating text, in such a way as to promote a particular problem definition, causal interpretation, moral evaluation, and/or treatment recommendation''.  Framing can be performed so subtly that an author can amplify or weaken perspectives without displaying overt bias \citep{tankard2001empirical}.  
% Mass media serves as a powerful vector for agenda setting \citep{setting_agenda}, establishing feedback loops where news frames not only shape public perception but also drive downstream political and cultural consequences \citep{chong_framing}.

As a result, framing is elusive by nature \citep{maher2001framing}, and terminology frequently becomes entangled \cite{baumer2015testing}. In particular, computational analyses often struggle because framing does not occur in isolation from the broader context of an article: what is being discussed (the topic), which evaluative lens is applied (the framing dimensions), and the affective tone conveyed (the sentiment) are often conflated \citep{otmakhova2024media, hassan-survey}.  As demonstrated in \autoref{fig:frames-examples}, two news stories may share the exact same overarching topic (\textit{Politics \& Policy}) yet evoke contrasting framing dimensions and project opposing overall sentiments (Negative vs.\ Positive).  With the ultimate goal of working towards a more faithful and operationalized realization of \citet{entman}'s framing theory, we propose a three-facet typology that disentangles and jointly captures \textit{topic}, \textit{framing dimensions}, and \textit{sentiment}.
% Analyzing framing in isolation risks confounding the thematic subject with the rhetorical lens, while omitting sentiment fails to capture the moral or evaluative stance that \citet{entman} identifies as core to framing. 
Despite growing interest in media framing, existing resources and computational benchmarks exhibit several critical limitations.  First, widely used news framing corpora \cite{media_frames, immigration, gunviolence} center almost exclusively on non-technical sociopolitical debates such as immigration and gun violence, failing to address the rapidly evolving socio-technical landscape of artificial intelligence.  Second, while prior work has examined AI media coverage \citep{ai_in_american}, its analysis concluded in 2018---missing the paradigm shift ushered in by ChatGPT and modern generative models---and its underlying dataset is not publicly available.  Finally, existing computational benchmarks frequently conflate thematic topics with rhetorical frames by restricting annotations to a single primary frame, or limit LLM evaluations to short texts like social media posts \citep{cot} and headlines \citep{pastorino_decoding}, leaving the capabilities of models on full-length, multi-label, and multi-facet news framing largely unexamined.

To bridge these gaps, this work investigates the following research questions:
\begin{enumerate}
    \item How is AI framed in post-ChatGPT media discourse across topics, sentiments, and ideological outlets?
    \item To what extent can language models reliably detect and learn these nuanced framing dimensions from full-length articles?
\end{enumerate}
To address these questions, we introduce a dedicated AI news framing dataset and conduct both empirical discourse analyses and computational evaluations.  The main contributions of this work are three-fold:
\begin{enumerate}
\item We construct a dataset of American news articles spanning 21 months (April 2024 to December 2025) from four news outlets, and annotated under a grounded three-facet typology capturing topic, multi-label framing dimensions, and sentiment.
\item We present an empirical and longitudinal analysis of AI coverage in the post-ChatGPT era, validating the utility of our typology by demonstrating a many-to-many relationship between topics and frames, while tracing rhetorical shifts and ideological coverage patterns.
\item We benchmark multiple LLMs across zero-shot, chain-of-thought, and supervised fine-tuning paradigms, revealing that multi-label frame detection remains substantially more challenging and benefits from domain-specific adaptation over inherent zero-shot capabilities, albeit with performance trade-offs across facets.
\end{enumerate}

\section{Related Work}
\label{sec:related} 
Previous works from the computational sciences and social sciences have formed a foundation for framing by providing datasets, updated framing typologies, analyses of their data, and the utilization of LLMs in frame detection. 

\paragraph{Datasets}
% In this work, annotation is done at the span level with multiple frames and one main frame chosen for the entirety of the article.  We choose not to follow this method as our three way typology is already a difficult task.  Instead of focusing on one main article level frame, we focus on the absence or presence of frames in the articles and the coverage of frames in our dataset.
\citet{media_frames} present a foundational work within news framing.  This work uses 15 generic news frames grounded in political science theory which were then used to annotate articles discussing topics such as smoking and same-sex marriage.  Subsequent works have applied frame analysis to augment datasets in novel domains.  Some of these domains include immigration \citep{immigration}, gun violence \citep{gunviolence}, news from Latin America \citep{mexico-colombia}, Chinese language \citep{cook2025dataset}, Brazilian Portuguese news \citep{daffara2025generalizability}, multi-lingual \citep{gmu_paper, piskorski2023semeval} and multi-modal \citep{gun_violence_multi_modal} settings.

While these works have provided framing datasets in a wide array of domains, none discuss AI news.  Our work addresses this limitation by introducing a news framing dataset comprised of articles discussing artificial intelligence which will become publicly available.

\paragraph{Framing Analysis}
Computational methods have been implemented to better understand the impact of frames.  Several works observe framing trends in different regions of the world such as: the U.S. and Britain \citep{nguyen2024news}, Russia \citep{russian_news}, Singapore \citep{singapore}, Chile \citep{chile}, the Global North and South \citep{ittefaq2025global}, and Belgium \citep{hendrickx2026tool}.  Other dimensions from which frame analysis has been approached include nanotechnology \citep{strekalova}, AI news from social media posts \citep{perceptions}, how important figures are characterized \citep{card2016analyzing}, and partisan differences in newspaper coverage of facial recognition \citep{shaikh2024recognize}. 

Perhaps most closely related to our work is \citet{ai_in_american} who apply news framing to American news articles written about AI.  While this work identifies key topics and frames from AI news, the most recent articles are from 2018, missing key events which may have shifted rhetoric such as the release of ChatGPT in 2022.  Additionally, they do not make their data publicly available.

\paragraph{Frame Detection}
 Several works aim to understand and improve frame detection from the model side, such as \citet{zhao2024media} who center on the event in the story, \citet{arora2025multi}'s work in which the authors identify frames in news article texts and photos using LLMs and vision models, and \citet{akyurek2020multi} who design a novel method for frame detection in a multilingual and multi-label setting.  \citet{cot} identify chain-of-thought reasoning as an effective method when prompting LLMs to identify frames in social media. \citet{pastorino_decoding} evaluate the capability of several LLMs in news headline frame detection across multiple domains and find that models are highly sensitive to prompting strategy and wording.  While these works provide insight into the capabilities of LLMs in various frame-detection settings, to our knowledge no works have investigated LLM capabilities along a framing typology that encapsulates topics, framing dimensions, and sentiment in a multi-task multi-label classification task.
\section{Dataset Construction}
\label{sec:data}

% \begin{figure*}[t]
%     \centering
%     \begin{subfigure}[t]{0.48\textwidth}
%         \centering
%         \includegraphics[width=\textwidth]{figures/data_dist/dist_topics.png}
%         \caption{Distribution of Topics}
%         \label{label1}
%     \end{subfigure}
%     \hfill
%     \begin{subfigure}[t]{0.48\textwidth}
%         \centering
%         \includegraphics[width=\textwidth]{figures/data_dist/dist_frames.png}
%         \caption{Distribution of Frames}
%         \label{label1}
%     \end{subfigure}
%     \hfill%
%     \begin{subfigure}[c]{0.48\textwidth}
%         \centering
%         \includegraphics[width=\textwidth]{figures/data_dist/dist_sentiment.png}%
%         \caption{Distribution of Sentiment}
%         \label{label1}
%     \end{subfigure}
%     \caption{Distribution of annotation labels in our dataset.\todo{Adjust the width of the bars to be the same across all three subfigures.}}
%     \label{fig:dataset-dist}
% \end{figure*}
\begin{figure*}[t]
    \centering
    \includegraphics[width=\textwidth]{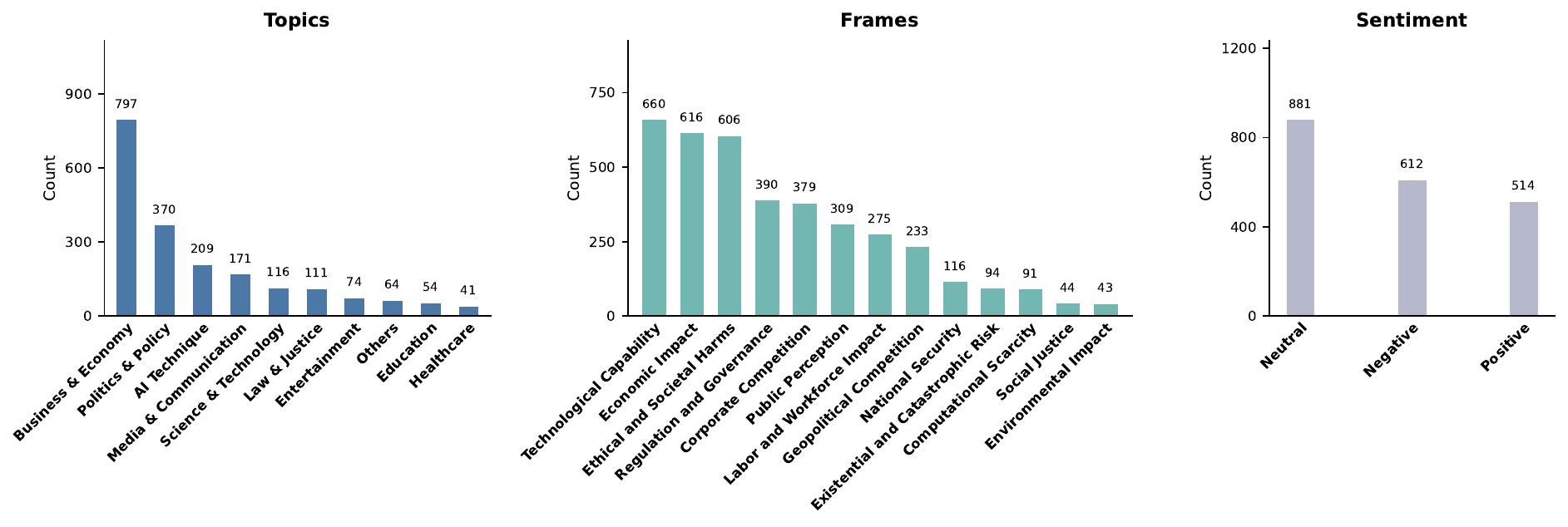}
    \caption{Distribution of topic, frame, and sentiment labels across the dataset.}
    \label{fig:label-distributions}
\end{figure*}

\paragraph{News Article Collection}
We collected news articles from the New York Times and Wall Street Journal through academic databases Nexis Uni and ProQuest using ``artificial intelligence" as a keyword.  We collected news articles using Google News from Fox News and CNN.  These four newspapers are representative of news sources that are both read and trusted by the American public \citep{pew_news}, and the presence of CNN and Fox News articles provide representation from left and right leaning sources respectively \citep{allsides_bias_ratings}.  

In order to ensure that artificial intelligence is a focus of each news article, we kept articles where AI related keywords are mentioned at least five times.  During the annotation process, any off-topic articles that were not filtered from the previous stage were discarded.  The news articles span a 21 month time period, starting from April 2024 and ending in December 2025.  Some statistics of the dataset can be seen in \autoref{tab:dataset_summary}.  Additional statistics can be seen in \autoref{app:dataset_stats}.

 % Fox News and CNN are included in the dataset as ideological foils (right and left leaning, respectively \citep{allsides_bias_ratings}) while both remaining mainstream and freely accessible in order to encapsulate articles that are representative of political leanings in the U.S. \note[Elizabeth]{Reword this?}  We put an effort into representing CNN and Fox News equally, but had difficulty collecting enough Fox News articles in our time range.  This key may be informative into which topics left leaning and right leaning news sources prioritize in their publications. 

\begin{table}[h]
\centering
\begin{tabular}{lr}
\toprule
\textbf{Statistic} & \textbf{Value} \\
\midrule
\multicolumn{2}{l}{\textit{Article Length (words)}} \\
\quad Shortest & 32 \\
\quad Longest  & 6168 \\
\quad Average  & 927 \\
\midrule
\multicolumn{2}{l}{\textit{News Sources (number of articles)}} \\
\quad New York Times & 720 \\
\quad Wall Street Journal & 531 \\
\quad CNN & 452 \\
\quad Fox News & 304 \\
\quad \textbf{Total} & \textbf{2,007} \\
\bottomrule
\end{tabular}
\caption{Summary of statistics from our dataset, including article lengths and source distribution.}
\label{tab:dataset_summary}
\end{table}

\paragraph{Framing Typology}
We finalize our typology that is grounded in theory and spans three facets: topic, frames, and sentiment.  We define the topic as \textit{what} is being discussed in the article and frames as \textit{how} the content is being discussed as per previous approaches \citep{strekalova, russian_news}.  The sentiment is defined as whether the author wrote positively, neutrally, or negatively about AI in the article.  
% The ultimate goal of this typology is to narrow the scope of the authors' intent from a more broad indication stemming from the topic, growing more specific through the frames and sentiment.  For example, an article with a \textsc{Regulation and Governance} frame labeled positively may indicate that the author is calling for de-regulation, whereas a negative sentiment with identical topic and frame could indicate that the author is advocating for more stringent regulation. 

% \citet{russian_news} demonstrate the utility in separating facets and show how sentiment can substantially alter the interpretation of a frame, such as immigration being viewed as helpful for the economy by creating jobs or detrimental by taking away jobs.  The nuance derived from our framing typology, and concurrently the difficulty that this creates as a classification task, is demonstrated in \autoref{fig:frames-examples}.

The frames were collected from related works \citep{singapore, ai_in_american, media_frames, chile, nguyen2024news, ittefaq2025global} and manually separated into topics and frames based on the aforementioned definitions.  
% Our aim was to aggregate frames concretely established in prior works that were curated both through political science theory and automatic techniques.  
Through this method we curate frames and topics which are both representational of the domain of AI news as well as having strong theoretical grounding.  This follows \citet{immigration}'s  strategy of utilizing both issue generic and issue specific frames. Following this strategy, our final typology was comprised of 10 topics, 13 frames, and 3 sentiments.  The final topics and frames and their definitions can be seen in \autoref{tab:ai_topics_frames} in the Appendix.

\paragraph{Data Annotation}
The annotation process was performed by two computer science graduate students who are fluent in English.  We did not use crowd-sourcing, as expert annotation has been shown to outperform crowd-based labeling for news framing tasks \citep{gmu_paper}.  The annotators worked independently from each other.  They met weekly to discuss the framing dimensions of the articles in order to establish a deeper understanding of the dimensions and ensure that a consensus could be made.  The annotation process began in December 2025 and continued for a duration of four months.

All annotations were done on the article level, as illustrated in \autoref{fig:frames-examples}.  
For each news article, the annotator was asked to choose one topic, as many frames as they saw present, and the sentiment of each article.  We ask for multiple frames in order to focus on the \textit{how} aspect of framing, which aligns with \citet{strekalova}'s approach.  Additionally, we find that choosing one topic simplifies an already arduous annotation task.  All frames are weighted equally in the occurrence of an annotation denoting multiple frames.  

% From the beginning of the annotation process, the annotators were asked to evaluate the coverage of the frames.  The frame \textsc{Computational Scarcity} was created by the annotators to address a frame present in the news articles which was not covered by the existing frames.  Previously annotated articles were re-annotated in order to assess if they contained a \textsc{Computational Scarcity} frame. \note[Elizabeth]{Could we even take this paragraph out?}

\paragraph{Agreement}
The annotation process for constructing framing datasets is non-trivial \citep{media_frames}.  In order to reduce the labor required of such a task, a subset of 993 articles in our dataset received two annotations.  A third annotator who is a domain expert acted as a tie-breaker.  They were shown two annotations for the same article and were asked to choose the most appropriate annotation to act as the gold-standard.  Following \citet{immigration}'s approach, we ensured that the entirety of our validation set received two annotations when we partitioned the dataset into a training split.  

As our dataset is constituted of both single label annotation (topic and sentiment) and multi-label annotations (frame), we used Cohen's Kappa and Krippendorff's Alpha with Jaccard as the distance metric to measure agreement respectively.  On our subset our annotators reached an agreement of $\kappa$ = 0.58 for the topic, $\alpha$ = 0.38 for the frames, and $\kappa$ = 0.64 for the sentiment.

Framing remains a nuanced task for annotators.  A large number of labels to choose from, the long form content of news articles, and the inherent subjectivity of the task \citep{media_frames} provides a difficult annotation task.  However, we find that our results are comparable with previous benchmarks on news framing.\footnote{For example,  $\kappa = 0.61$, $\alpha = 0.103$ in  \citet{gmu_paper}; $\kappa = 0.60$, $\alpha = 0.23$ in \citet{media_frames}; $\alpha = 0.465$ in \citet{cook2025dataset}; $\alpha = 0.342$ in \citet{piskorski2023semeval}.}

\section{Validation and Analysis of Annotated Facets}
\label{sec:analysis}
In this section, we analyze the annotated articles to validate our multi-facet annotation scheme and examine the real-world discourse patterns captured by our dataset. Specifically, we evaluate the distinctiveness and interdependencies of topics and frames through correlation analysis.  We also track their temporal dynamics alongside sentiment across the 21-month collection period to ensure that our annotations capture shifts in AI coverage.

\paragraph{Frame-Topic Correlation Analysis}  
\begin{figure*}[t]
    \centering
    \includegraphics[width=0.8\textwidth]{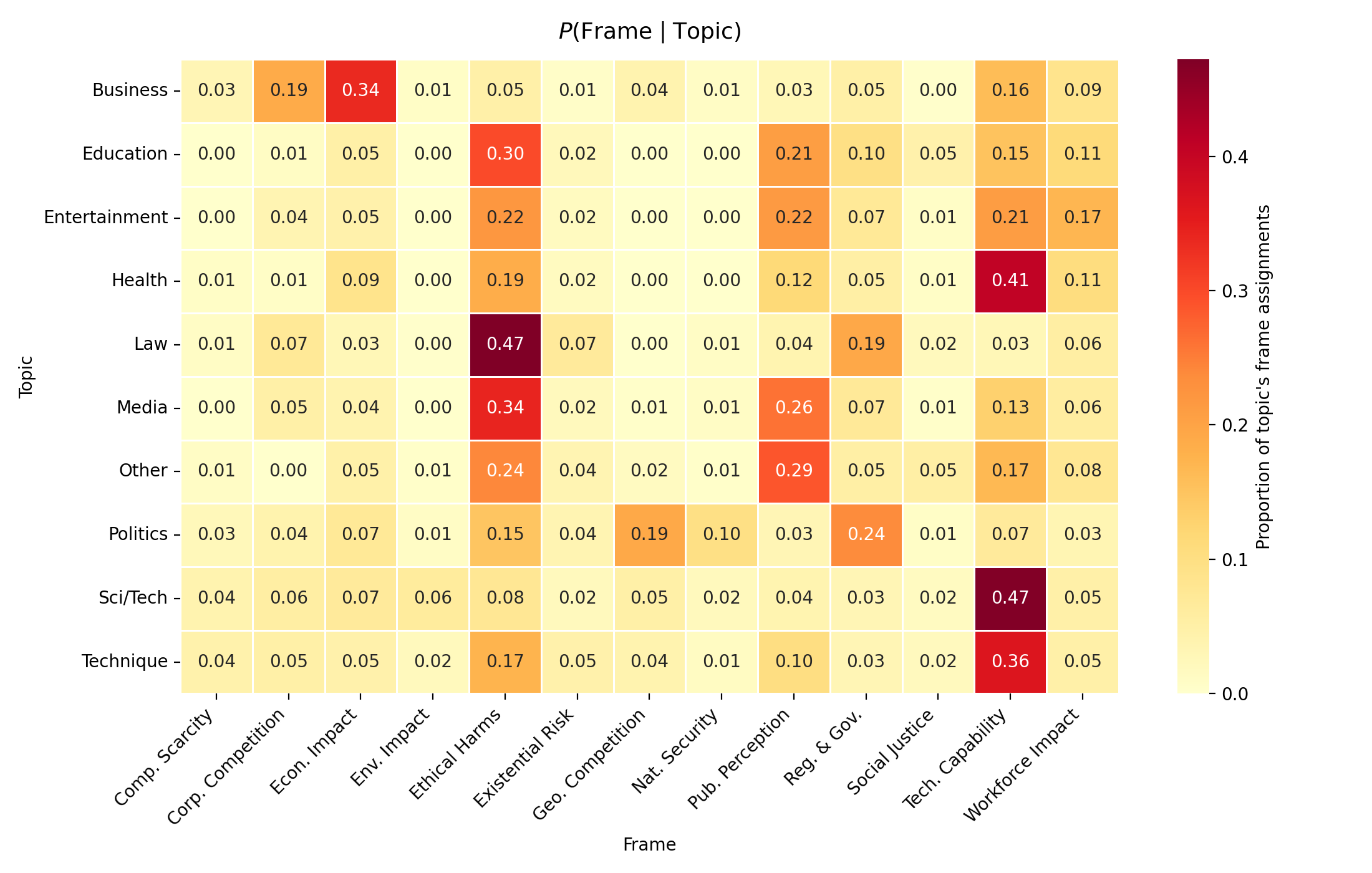}
    \caption{A heat map demonstrating the many-to-many relationship between topics and frames in our data.}
    \label{fig:heatmap}
\end{figure*}
Our work follows precedent for separating topics from frames, as these two facets emphasize different aspects of what the author is trying to convey.  Our expectation in the utility of separating these two facets is that they do not display a one-to-one relationship (one topic is only associated with one frame) or a one-to-many relationship (one topic is associated with many frames, but these frames are only associated with that one topic).  Indeed, a many-to-many relationship between our topics and frames is seen in the heat map in \autoref{fig:heatmap} that visualizes the mappings between topics and frames.  Additional visualizations in the form of bipartite graphs can be seen in the Appendix in \autoref{fig:bipartite} and \autoref{fig:bipartite-subset}.

\begin{figure*}[t]
    \centering
    \includegraphics[width=\textwidth]{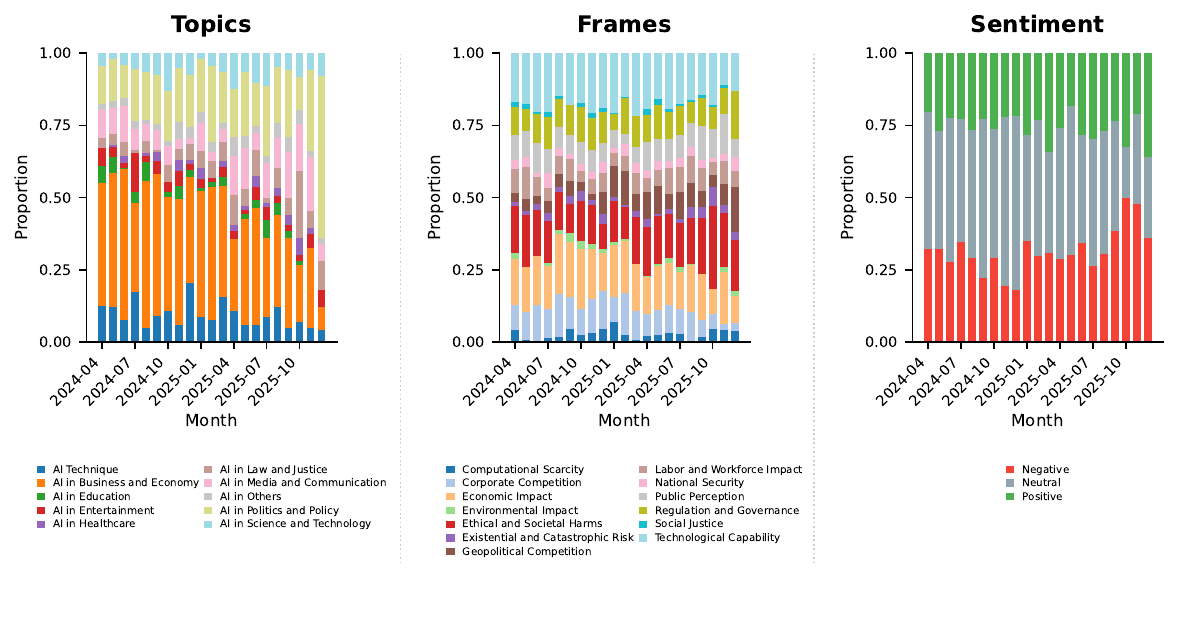}
    \caption{Distribution of topics, frames, and sentiment across the temporal dimension, ranging from April 2024 to December 2025.}
    \label{fig:frames-discussion}
\end{figure*}

\paragraph{Temporal Dynamics}
We can see the temporal shift in the topics, frames, and sentiment found in the news articles in  \autoref{fig:frames-discussion}.  In 2024, \textsc{Business \& Economy} was a main focal point of the articles, aligning with \citet{ai_in_american} who found that AI is discussed overwhelmingly from a business standpoint in their data.  However, this trend starts to shift in early 2025 where topics such as \textsc{Law and Justice}, \textsc{Media and Communication}, and \textsc{Politics and Policy} become more frequent.  We observe a similar trend with the frames, as we a see a higher prevalence of economic based frames (\textsc{Economic Impact} and \textsc{Corporate Competition}) in the beginning of 2024 shift to highlight \textsc{Ethical \& Societal Harms}.  We can see a polarization of articles discussing AI beginning in 2025, where the number of articles discussing AI neutrally begins to decrease and those discussing AI negatively increase. 

Several events occurred around these months that may have influenced the changes of the topics, frames, and sentiment, such as lawsuits claiming AI caused harm to minors\footnote{https://www.documentcloud.org/documents/26078522-raine-vs-openai-complaint/}, federal legislation\footnote{https://www.congress.gov/bill/119th-congress/senate-bill/3062/text}, and the release of OpenAI's Sora 2\footnote{https://openai.com/index/sora-2/} triggering discussion about deepfakes.

The many-to-many relationship between topics and frames combined with the constantly evolving nature of the frames reported in news articles along the temporal dimension suggests that frame-detection on our data may prove to be a difficult task as the models are required to capture these correlations in their predictions.  We analyze this elusivity further by looking at the dynamics of frames present in left leaning and right leaning news articles which can be seen in \autoref{app:pol_affiliation}.

\section{Empirical Evaluation: Multi-Task Multi-Label Classification}
\label{sec:frame-detection} 

In this section, we evaluate the performance of various LLMs under various settings on our dataset. We evaluate the models in two paradigms: zero-shot and supervised fine-tuning.  The zero-shot setting allows us to understand how well the models can perform on this task without any prior knowledge, while the fine-tuning setting illustrates any changes in performance when trained on our dataset.  We evaluate the models on three facets of our typology: topic, sentiment, and frames.  The distribution of the ground truth topics, frames, and sentiment of the dataset can be viewed in \autoref{fig:label-distributions}.  The results of these experiments can be seen in \autoref{tab:llm-evaluation-zero-shot} and \autoref{tab:llm-evaluation-fine-tuned}.

\begin{table*}[ht]
\centering
\small
\setlength{\tabcolsep}{2.5pt}
% \begin{tabular}{llcccccccccccccc}
\begin{tabular}{@{} l l *{14}{c} @{}} % '@{}' removes padding at outer edges
\toprule
& & \multicolumn{4}{c}{\textbf{Topic}}
& \multicolumn{4}{c}{\textbf{Sentiment}}
& \multicolumn{6}{c}{\textbf{Frames}} \\
\cmidrule(lr){3-6}
\cmidrule(lr){7-10}
\cmidrule(lr){11-16}

\textbf{Model} & \textbf{Setting}
& Acc ($\uparrow$) & P ($\uparrow$) & R ($\uparrow$) & F$_1$ ($\uparrow$)
& Acc ($\uparrow$) & P ($\uparrow$) & R ($\uparrow$) & F$_1$ ($\uparrow$)
& Acc ($\uparrow$) & P ($\uparrow$) & R ($\uparrow$) & F$_1$ ($\uparrow$)
& HL ($\downarrow$) & LRAP ($\uparrow$) \\
\midrule

Gemma 4 & Per-facet & 0.577 & 0.547 & 0.567 & 0.511 & 0.653 & 0.665 & 0.643 & 0.651 & 0.006 & 0.283 & \textbf{0.919} & 0.416 & 0.328 & 0.317 \\
        & Joint    & 0.582 & 0.550 & 0.547 & 0.506 & 0.685 & 0.694 & 0.678 & 0.682 & \textbf{0.230} & 0.359 & 0.828 & 0.487 & 0.221 & 0.393 \\
        & CoT & 0.644 & 0.620 & 0.578 & 0.581 & 0.666 & 0.668 & 0.671 & 0.668 & 0.037 & 0.380 & 0.768 & 0.498 & 0.197 & 0.402 \\
\midrule

GPT-5.5 & Per-facet & 0.701 & 0.629 & \textbf{0.674} & 0.625 & 0.719 & 0.718 & 0.726 & 0.720 & 0.020 & 0.360 & 0.447 & 0.390 & 0.185 & 0.286 \\
        & Joint    & \textbf{0.706} & 0.634 & 0.663 & 0.621 & \textbf{0.730} & 0.738 & 0.725 & \textbf{0.728} & 0.068 & 0.461 & 0.844 & 0.584 & 0.158 & 0.483 \\
        & CoT& 0.711 & 0.638 & 0.671 & 0.627 & 0.727 & 0.730 & \textbf{0.727} & 0.726 & 0.067 & 0.461 & 0.819 & 0.580 & 0.162 & 0.477 \\
\midrule

Llama 3 & Per-facet & 0.546 & 0.491 & 0.525 & 0.487 & 0.585 & 0.581 & 0.597 &  0.584 & 0.003 & 0.174 & 0.839 & 0.275 & 0.565 & 0.230 \\
        & Joint & 0.316 & 0.458 & 0.325 & 0.322 & 0.593 & 0.657 & 0.575 & 0.598 & 0.003 & 0.294 & 0.547 & 0.356 & 0.285 & 0.300 \\
         & CoT & 0.366 & 0.507 & 0.385 & 0.385 & 0.626 & 0.667 & 0.603 & 0.622 & 0.006 & 0.327 & 0.537 & 0.370 & 0.268 & 0.316 \\

\midrule

Llama 4 & Per-facet & 0.507 & \textbf{0.733} & 0.526 & 0.539 & 0.649 & 0.655 & 0.676 & 0.657 & 0.007 & 0.234 & 0.746 & 0.334 & 0.361 & 0.295 \\
        & Joint    & 0.334 & 0.626 & 0.391 & 0.413 & 0.595 & 0.638 & 0.640 & 0.608 & 0.038 & 0.440 & 0.524 & 0.424 & 0.190 & 0.378 \\
        & CoT & 0.326 & 0.649 & 0.379 & 0.412 & 0.598 & 0.652 & 0.638 & 0.616 & 0.051 & 0.521 & 0.441 & 0.405 & 0.175 & 0.376 \\
\midrule

Qwen 3.6 & Per-facet & 0.695 & 0.643 & 0.659 & 0.618 & 0.702 & 0.731
 & 0.678 & 0.687 & 0.103 & 0.433 & 0.815 & 0.559 & 0.161 & 0.492 \\
         & Joint & 0.696 & 0.649 & 0.632 & 0.609 & 0.699 & \textbf{0.740} & 0.669 & 0.683 & 0.163 & \textbf{0.551} & 0.715 & \textbf{0.605} & \textbf{0.123} & \textbf{0.541} \\
         & CoT       & 0.685 & 0.715 & 0.618 & \textbf{0.635} & 0.694 & \textbf{0.740} & 0.663 & 0.678 & 0.096 & 0.547 & 0.462 & 0.484 & 0.132 & 0.402 \\

\bottomrule
\end{tabular}
\caption{Performance of LLMs across different zero-shot settings. The performance is measured on the whole annotated dataset.}
\label{tab:llm-evaluation-zero-shot}
\end{table*}

\begin{table*}[ht]
\centering
\small
\setlength{\tabcolsep}{2.5pt}
\begin{tabular}{@{} l *{14}{c} @{}}
\toprule
& \multicolumn{4}{c}{\textbf{Topic}}
& \multicolumn{4}{c}{\textbf{Sentiment}}
& \multicolumn{6}{c}{\textbf{Frames}} \\
\cmidrule(lr){2-5}
\cmidrule(lr){6-9}
\cmidrule(lr){10-15}

\textbf{Model}
& Acc ($\uparrow$) & P ($\uparrow$) & R ($\uparrow$) & F$_1$ ($\uparrow$)
& Acc ($\uparrow$) & P ($\uparrow$) & R ($\uparrow$) & F$_1$ ($\uparrow$)
& Acc ($\uparrow$) & P ($\uparrow$) & R ($\uparrow$) & F$_1$ ($\uparrow$)
& HL ($\downarrow$) & LRAP ($\uparrow$) \\
\midrule

\multicolumn{15}{l}{\textbf{Zero-Shot Baselines}} \\
\midrule

Gemma 4
& 0.655 & 0.661 & 0.577 & 0.601
& \textbf{0.675} & 0.674 & 0.676 & \textbf{0.675}
& 0.041 & 0.417 & \textbf{0.761} & \textbf{0.531} & 0.186 & 0.444 \\

Llama 3
& 0.376 & 0.521 & 0.385 & 0.394
& 0.655 & \textbf{0.688} & 0.637 & 0.653
& 0.008 & 0.350 & 0.529 & 0.380 & 0.267 & 0.340 \\

\midrule
\multicolumn{15}{l}{\textbf{Fine-Tuned Models}} \\
\midrule

Gemma 4
&  0.715 & 0.656 &  0.608 & 0.621
& 0.672 & 0.668 & \textbf{0.679} & 0.673
& 0.226 & 0.603 &  0.403 & 0.472 &  0.110 & 0.586\\

Llama 3
& \textbf{0.741} & \textbf{0.668} & \textbf{0.619} & \textbf{0.629}
& 0.615 & 0.607 & 0.638 & 0.615
& \textbf{0.245} & \textbf{0.719} & 0.360 & 0.440 & \textbf{0.109} & \textbf{0.591} \\

RoBERTa Shared Encoder
& 0.703 & 0.637 & 0.617 & 0.618
& 0.633 & 0.623 & 0.650 & 0.630
& 0.176 & 0.510 & 0.200 & 0.248 & 0.124 & 0.497 \\

RoBERTa Single Classifier
& 0.695 & 0.637 & 0.528 & 0.548
& 0.642 & 0.642 & 0.657 & 0.646
& 0.176 & 0.331 & 0.170 & 0.214 & 0.122 & 0.497 \\

\bottomrule
\end{tabular}
\caption{Performance of fine-tuned models compared against their best-performing zero-shot baselines. The zero-shot baselines are calculated based on the test set in the fine-tuning setting for fair comparison to the fine-tuned models.}
\label{tab:llm-evaluation-fine-tuned}
\end{table*}

\subsection{Experimental Setup}
\label{sec:experimental-setup}
As each news article is annotated with topic, sentiment, and potentially multiple frames, we formulate the task as multi-task multi-label classification.
Complete details regarding prompts, training configurations, and hyper-parameters are provided in \autoref{app:exp-setup}, \autoref{app:prompts}, and \autoref{tab:lora_hyperparameters}.

\paragraph{Models and Prompting}
We evaluate five LLMs zero-shot (Llama 3 8B, Llama 4 Scout 109B, Gemma 4 8B, Qwen 3.6 35B, and GPT-5.5) across three prompting strategies: predicting each facet independently (\textit{per-facet}), all facets concurrently (\textit{joint}), and using chain-of-thought reasoning (\textit{CoT}; prompt templates in \autoref{app:prompts}).  Note that, while few-shot learning is a valuable prompting strategy for LLMs in news framing detection \citep{pastorino_decoding}, we were unable to test this strategy due to the long form nature of the input (instructions, definitions, and articles) given the context constraints of the models. 
For supervised fine-tuning, we split the data into train, validation, and test sets (1,123 / 281 / 603 articles) and adapt Llama 3 and Gemma 4 via LoRA \citep{lora}. 
We also train RoBERTa \citep{roberta} under two architectures: separate encoders per task (\textit{Single Classifier}) and a shared encoder with task-specific heads (\textit{Shared Encoder}).

\paragraph{Evaluation Metrics}
We evaluate performance across all facets using accuracy (exact match for multi-label frames), macro-averaged precision, recall, and $F_1$ scores. For the multi-label frame facet, we additionally report Hamming loss (HL) and Label Ranking Average Precision (LRAP).

\subsection{Results}
\paragraph{Zero-Shot Prompting}
The results in \autoref{tab:llm-evaluation-zero-shot} show that LLMs are sensitive to prompting strategy, as performance varies between prompts, models, and classification facet without one clear superior prompting strategy.  These results align with \citet{pastorino_decoding},  who observe a similar phenomenon on a different news framing dataset.  
One trend that we can observe is that LLMs tend to perform better on a joint prediction task, as a majority of the best results stem from this prompting style.  This suggests that the information utilized to predict one facet may be useful in predicting another.  

\paragraph{Fine-Tuning LLMs}
As shown in \autoref{tab:llm-evaluation-fine-tuned}, supervised fine-tuning does not uniformly benefit all facets and models; instead, it forces models into difficult trade-offs across metrics and tasks, suggesting that simple fine-tuning may not always be optimal for this complex setting.

For example, while fine-tuning substantially improved Llama 3's topic and frame detection (raising frame $F_1$ from $0.380$ to $0.440$), it did so by trading recall for precision on frames, alongside a noticeable decline in sentiment classification. 
Gemma 4 presents an even sharper manifestation of this trade-off. While zero-shot Gemma 4 achieved strong balanced $F_1$ by casting a wider net, fine-tuning led it to adopt an overly conservative prediction policy: although precision, exact-match accuracy, and ranking metrics (LRAP) improved substantially on frames, recall collapsed ($0.761 \to 0.403$), dragging down its macro $F_1$ ($0.531 \to 0.472$). Coupled with a decline in sentiment performance, this indicates that standard sequence-to-sequence fine-tuning heavily penalizes false-positive generation, causing the model to restrict its predictions to only the highest-confidence labels.

The RoBERTa experiments mirror this trade-off from an architectural perspective, illustrating the dilemma between hard parameter sharing and task-specific isolation. 
As shown in \autoref{tab:llm-evaluation-fine-tuned}, the Shared Encoder benefits the more structurally related facets—improving topic and frame detection by capturing cross-facet contextual dependencies during encoding. 
However, this joint representation comes at the expense of sentiment classification, where the independent Single Classifier architecture achieves superior performance. 
Furthermore, both RoBERTa variants struggle severely with frame recall ($R \le 0.200$), indicating that standard discriminative heads are fundamentally constrained when handling high-cardinality multi-label framing without task-calibrated architectures.

\paragraph{Discussion}
Across both generative LLMs and discriminative encoders, a consistent pattern emerges: standard fine-tuning and simple parameter sharing force models into rigid compromises on prediction performance across the different facets. These findings reveal that monolithic fine-tuning is limited for multi-facet discourse analysis. In particular, future work should explore modular parameter-efficient routing (e.g., facet-specific adapters or mixture-of-experts) to decouple task-specific information from shared representations, allowing models to maintain high precision and recall across all facets.

In addition, although it is difficult to directly compare our results with other datasets which have varying domains and framing typologies, we notice that the LLMs in this experiment were not able to perform an exact-match on the framing dimensions accurately, aligning with the patterns observed by \citet{gmu_paper}. The frame aspect is the most difficult component of this dataset due to the large amount of frames combined with the multi-label aspect of the classification task.  These results corroborate prior works which find that frame detection remains a nuanced task requiring background domain knowledge that LLMs may not have encapsulated during pretraining \citep{otmakhova2024media, immigration, gmu_paper}.  We observe substantial variation in performance across models, prompting strategies, and architectures across the three facets of this dataset. These results demonstrate that simple fine-tuning and uniform prompting struggle to balance the competing demands of multi-facet discourse analysis, motivating further research into architectures and training objectives that can calibrate the trade-off between precision and recall while increasing performance consistently across each task.

\section{Conclusion}
\label{sec:con}

This work provides a publicly available framing dataset in a novel AI news domain using a framing typology with three facets: the topic, the framing dimensions, and overall sentiment.  Through this dataset, we conducted an empirical analysis of the rhetoric propagated by news media in the U.S. when discussing AI along a 21 month time span.  We performed an LLM evaluation on our dataset which showed promising results on the topic and sentiment facets, but demonstrate that there is still much work to be done on the frame detection level. Additionally, our results display performance trade-offs between prompting and paradigm strategies, motivating further research into architectures and training objectives for this news framing task. 
\section{Limitations}
\label{sec:limitations}

This work offers a news framing dataset within the AI news domain.  We are limited by the articles that we were able to collect through Google News and online databases.  This work only consists of English language data of American news and could benefit from multi-lingual content from different countries.  During our annotation task, we asked annotators to denote one topic per article and a sentiment of only positive, neutral, or negative.  We could expand the annotation task to multi-topic as well as increase the scale for sentiment (e.g. positive, neutral-positive, neutral, etc.).  The data is comprised of articles from four news sources and could benefit from a larger pool of newspapers with a more robust representation of political leaning.  Additionally, annotation is inherently subjective which combined with a small pool of annotators can risk over-generalization.

\bibliography{custom}

\appendix

% \section{Appendix}\note[YJ]{Make the section title more descriptive}
% \label{sec:appendix}

\begin{table*}
\centering
\small
\caption{Overview of AI Topics and Frames}
\label{tab:ai_topics_frames}
\begin{tabular}{p{2cm} p{4cm} p{9cm}}
\toprule
\textbf{Type} & \textbf{Category} & \textbf{Description} \\
\midrule

% Topics
Topics
& AI Technique & Techniques and methods used in AI, such as machine learning algorithms, neural networks, and natural language processing. \\
& AI in Science and Technology & Applications of AI in scientific research, technological development, and innovation. \\
& AI in Business and Economy & The role of AI in transforming business practices, economic models, and market dynamics. \\
& AI in Politics and Policy & The use of AI in making policy decisions and shaping political discourse. \\
& AI in Entertainment & The influence of AI on the entertainment industry, including content creation and distribution. \\
& AI in Education & The role of AI in transforming educational practices, learning experiences, and access to knowledge. \\
& AI in Healthcare & Applications of AI in medical research, diagnostics, treatment, and patient care. \\
& AI in Law and Justice & The use of AI within legal and judicial contexts (e.g., policing, courts, legal decision-making) and legal challenges involving AI, including lawsuits, copyright disputes, liability claims, and regulatory actions. \\
& AI in Media and Communication & The role of AI in journalism, content generation (e.g., deepfakes), social media, as well as use of AI for daily communication (e.g. companion bots). \\
& AI in Others & Other domains where AI is applied or discussed. \\

\midrule

% Frames
Frames
& Technological Capability & Technological aspects of AI, such as its capabilities, features, advancements in the field or lack thereof. \\
& Economic Impact & The effects on economic factors, including productivity, growth, and market dynamics. \\
& Labor and Workforce Impact & Effects of AI on jobs, including displacement, creation of new roles, and workforce re-skilling. \\
& Ethical and Societal Harms & Risks and challenges related to bias, fairness, privacy, accountability, and other societal implications. \\
& Existential and Catastrophic Risk & Dangers of AI related to long-term, large-scale threats, including loss of human control. \\
& Geopolitical Competition & Competition between countries for AI leadership and influence. \\
& Corporate Competition & Competition among companies to develop, adopt, and deploy AI technologies. \\
& Regulation and Governance & The need for AI to be controlled or regulated by governments or other institutions. \\
& Public Perception & Public opinion, attitudes, or acceptance of AI. \\
& National Security & Use of AI in military, defense, and national security contexts, including autonomous weapons and surveillance. \\
& Environmental Impact & The effect of AI on the natural environment, including energy consumption and carbon footprint. \\
& Social Justice & The role of AI in either exacerbating or mitigating social inequalities and its impact on marginalized communities. \\
& Computational Scarcity & Constraints related to limited computational resources required for developing and deploying AI systems, resulting inequalities in who can build, scale, and benefit from advanced AI technologies. \\
\bottomrule
\end{tabular}
\end{table*}

\section{Political Affiliation}
\label{app:pol_affiliation}
% As public opinion is still forming, this could imply that political positioning is still taking place as well.  For example, public opinion polls show in 2023, Republicans were more concerned about AI than excited, while Democrats were more excited than concerned \citep{anderson2025republicans}.  This gap has been bridged by either side into 2025 where both sides showed equal concern about AI, yet this shifting in political opinion has not received coverage in past news framing works.  
In order to understand how the stances of political parties within the U.S. are taking shape, we take a subset of the dataset and analyze trends comparing Fox News and CNN, two publications which are right leaning and left leaning respectively \citep{allsides_bias_ratings}. 

\begin{figure*}[t]
    \centering
    \begin{subfigure}[t]{0.48\textwidth}
        \centering
        \includegraphics[width=\textwidth, height=12cm, keepaspectratio=true]{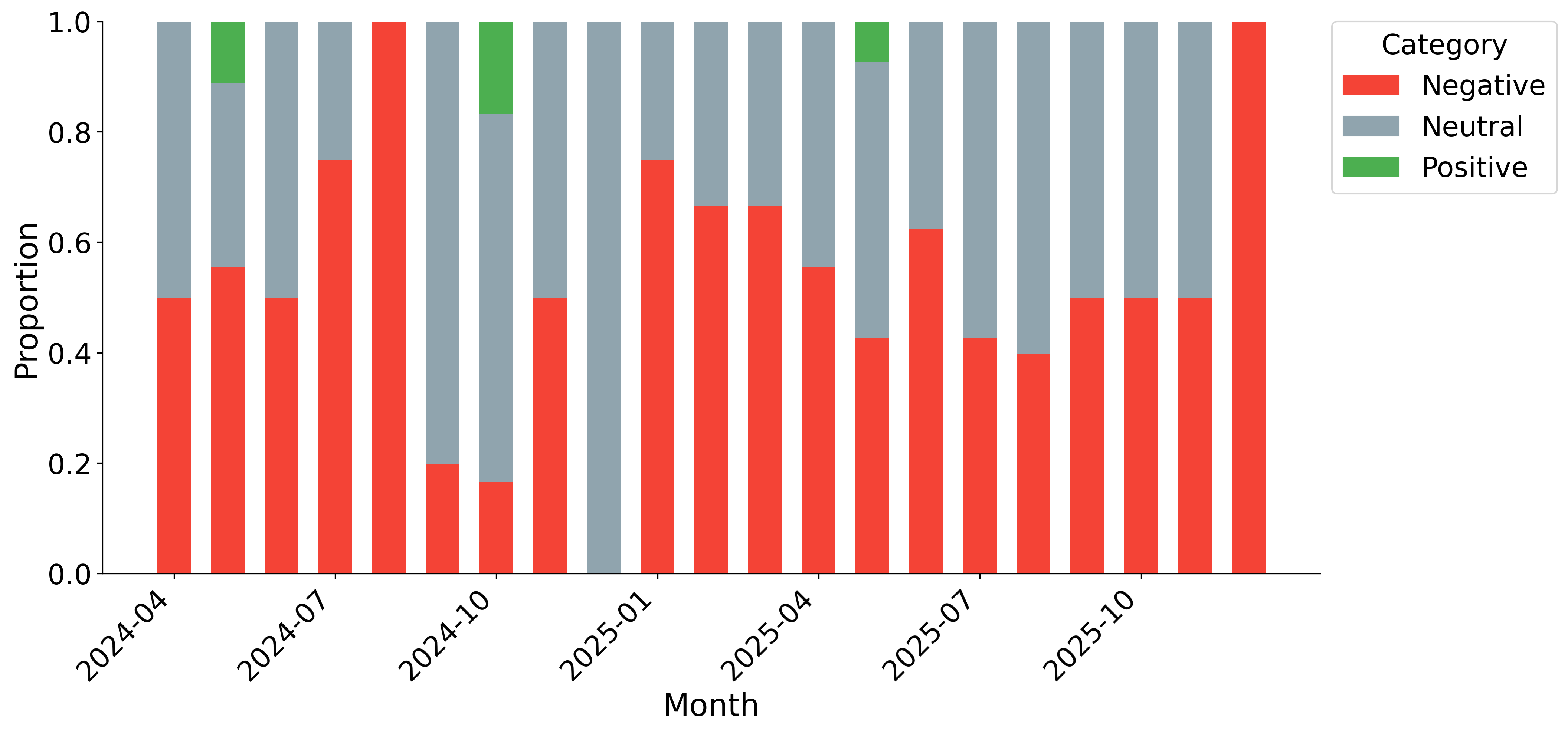}
        \caption{CNN}
        \label{fig:rog-sentiment-cnn}
    \end{subfigure}
    \hfill
    \begin{subfigure}[t]{0.48\textwidth}
        \centering
        \includegraphics[width=\textwidth, height=8cm, keepaspectratio=true]{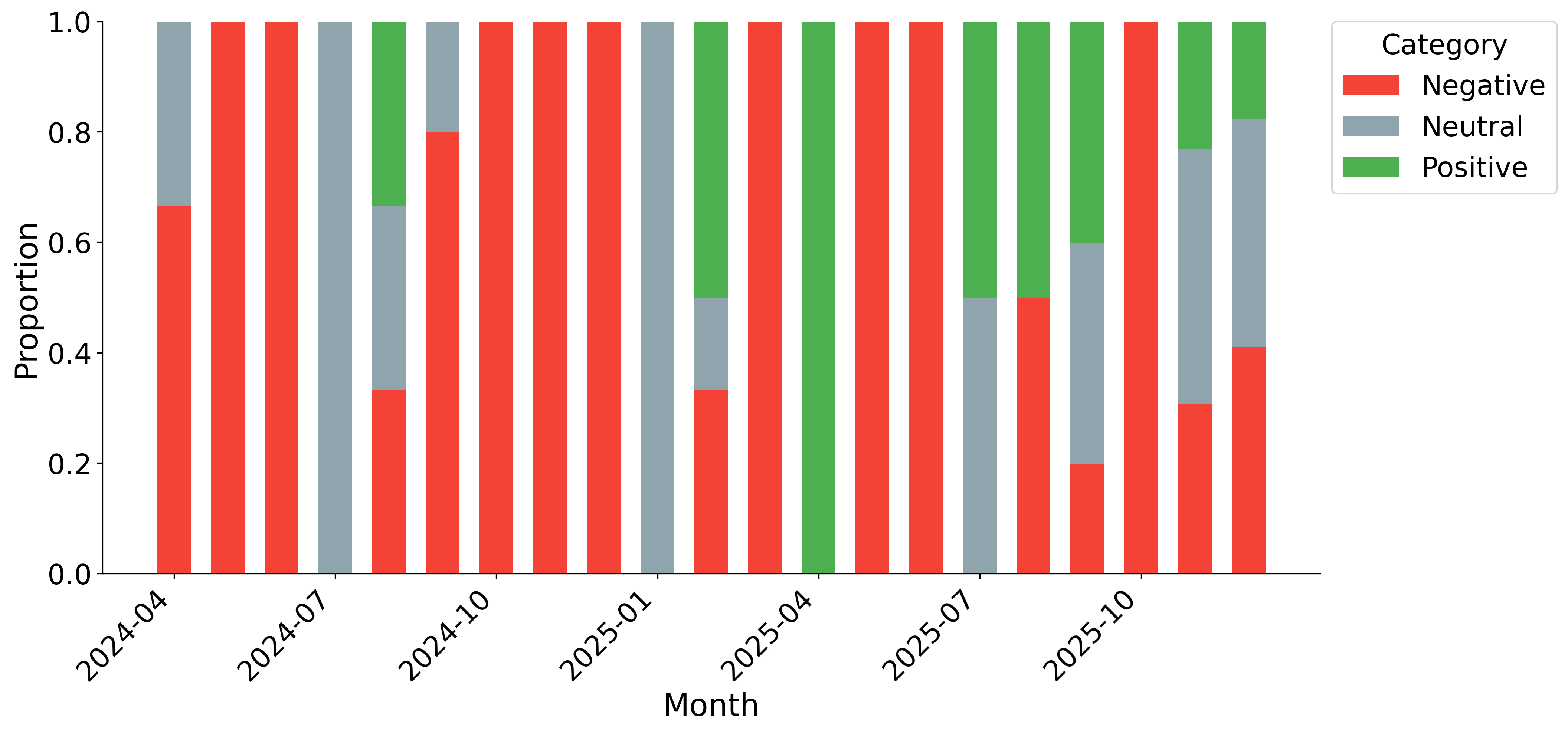}
        \caption{Fox News}
        \label{fig:rog-sentiment-fox}
    \end{subfigure}
    \caption{Regulation \& Governance frame with sentiment comparison (CNN \& Fox News).}
    \label{fig:rog-sentiment}
\end{figure*}

A public opinion poll from 2025 questioned Americans on their views on AI, separating responders based on their political leaning: left leaning responders denote a slight preference for more stringent regulation of AI over their right leaning counterparts \citep{reuters_ipsos_aug2025_topline}.  We isolated the articles in our subset that contained the frame \textsc{Regulation and Governance} and considered the sentiment in the annotations.  Interestingly, as shown in \autoref{fig:rog-sentiment},  the Fox News articles have a higher occurrence of the \textsc{Regulation and Governance} frame that receives a positive sentiment. This paradoxical relationship between the \textsc{Regulation and Governance} frame and positive sentiment suggests the author may be supporting de-regulation, which is supported by \citet{russian_news}'s discussion on sentiment and how it can be used to denote the author's position.  On the other hand, the CNN articles containing the same frame almost never receive a positive sentiment. These findings point to \citet{chong_framing}'s work highlighting the way that frames seep into the media, public opinion, and political sphere.

\begin{figure*}[t]
    \centering
    \includegraphics[width=0.95\textwidth]{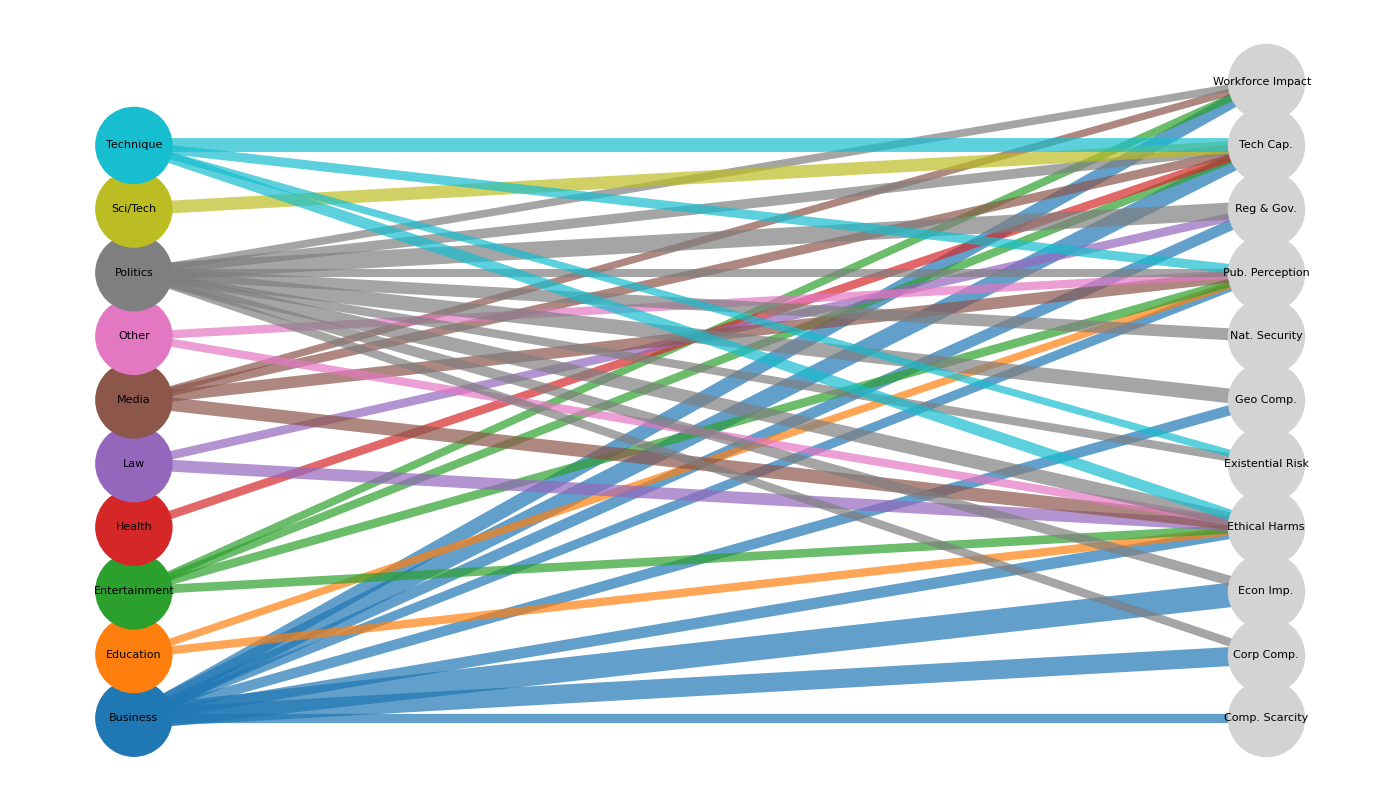}
    \caption{The full-colored bipartite graph demonstrating the many-to-many relationships between our topics and frames}
    \label{fig:bipartite}
\end{figure*}

\begin{figure*}[t]
    \centering
    \includegraphics[width=0.95\textwidth]{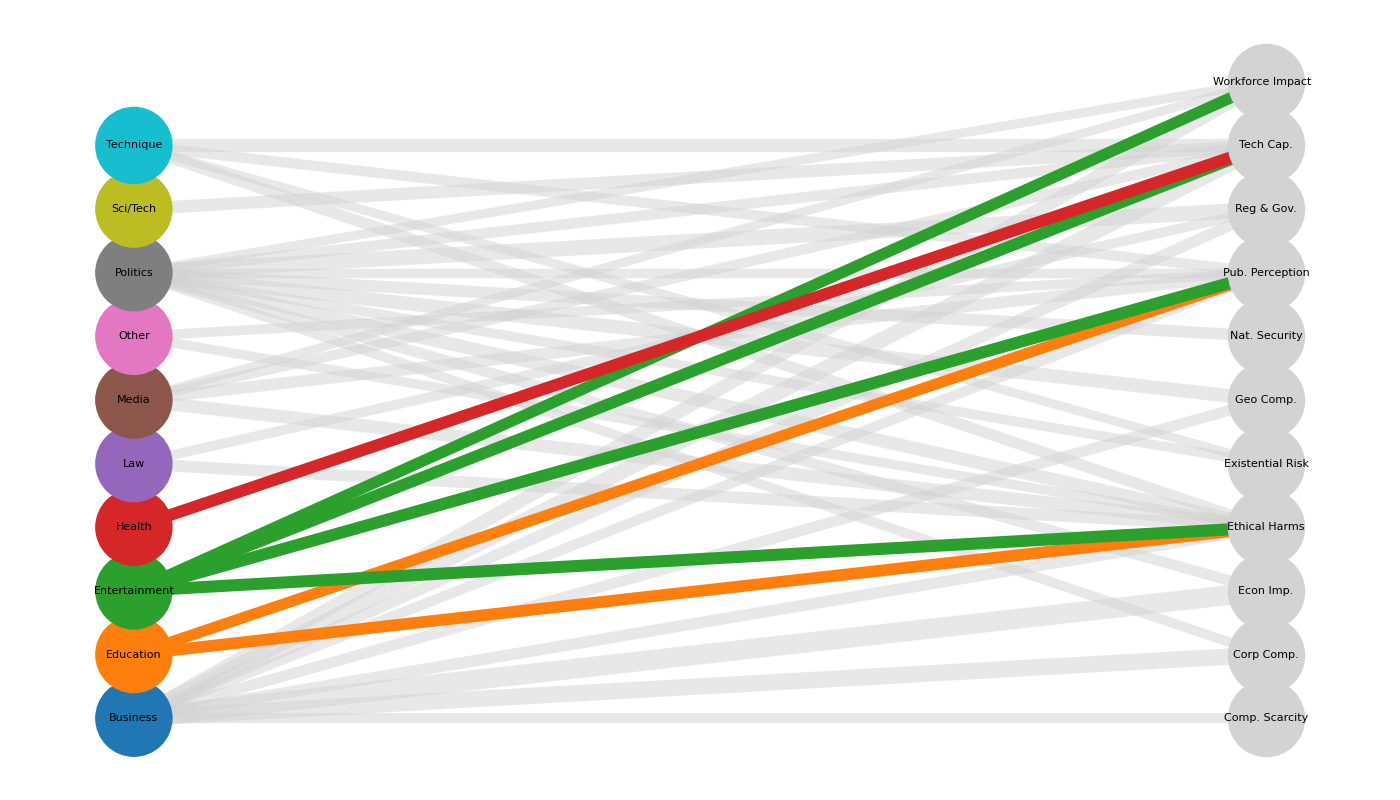}
    \caption{Bipartite graph demonstrating the relationship between the topics on the left side and the frames on the right side. A subset of our topics (\textsc{Health}, \textsc{Entertainment}, and \textsc{Education}) and their corresponding relations are highlighted for the purpose of better visualization. The connections between nodes signify an occurrence of at least 20 times in our dataset.}
    \label{fig:bipartite-subset}
\end{figure*}

\begin{figure*}[t]
    \centering
    \includegraphics[width=0.95\textwidth]{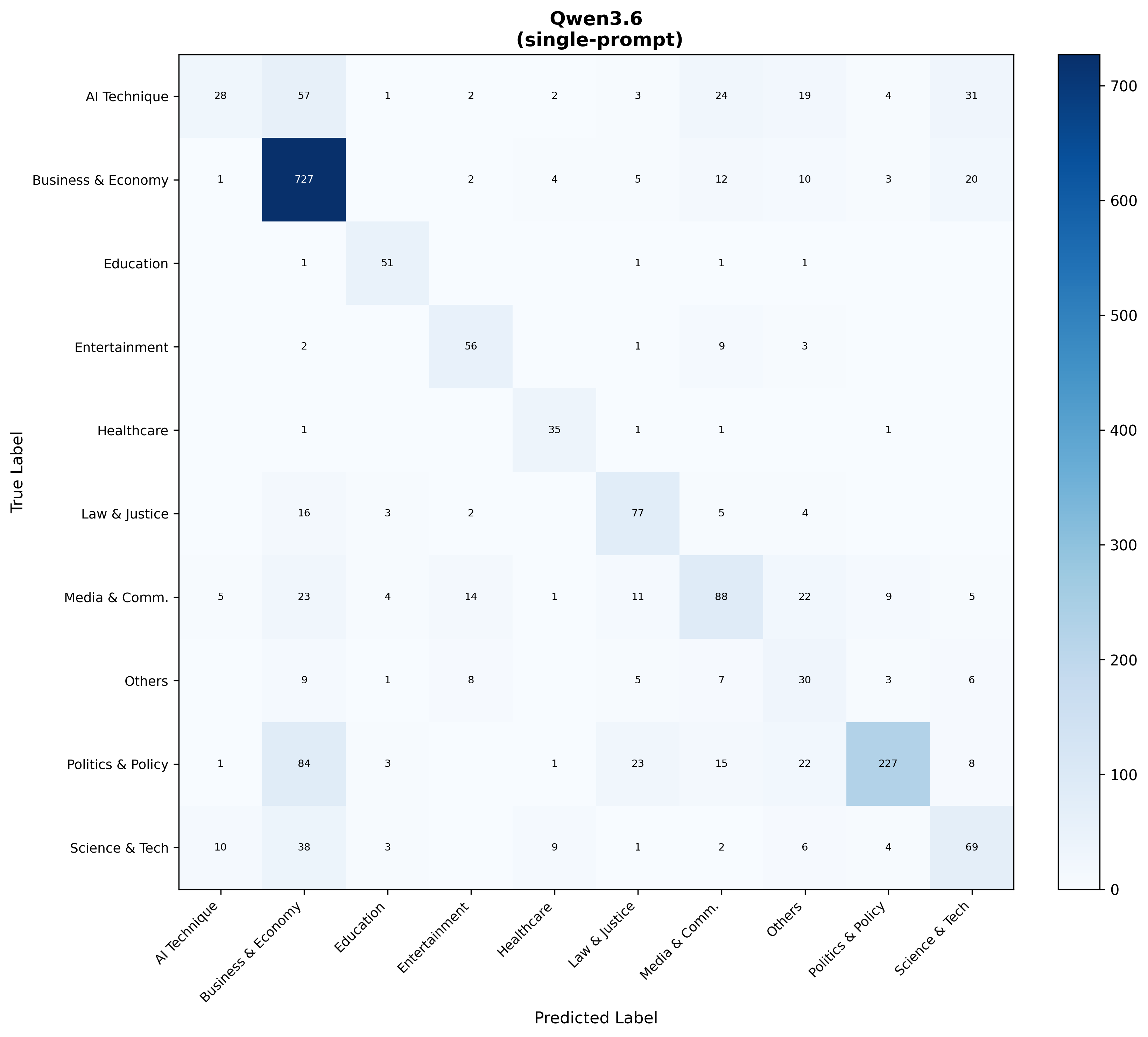}
    \caption{Confusion matrix of the generated topics from Qwen 3.6 (single-prompt) compared to the ground truth.}
    \label{fig:cm_qwen_single}
\end{figure*}

\begin{figure*}[t]
    \centering
    \includegraphics[width=0.48\textwidth]{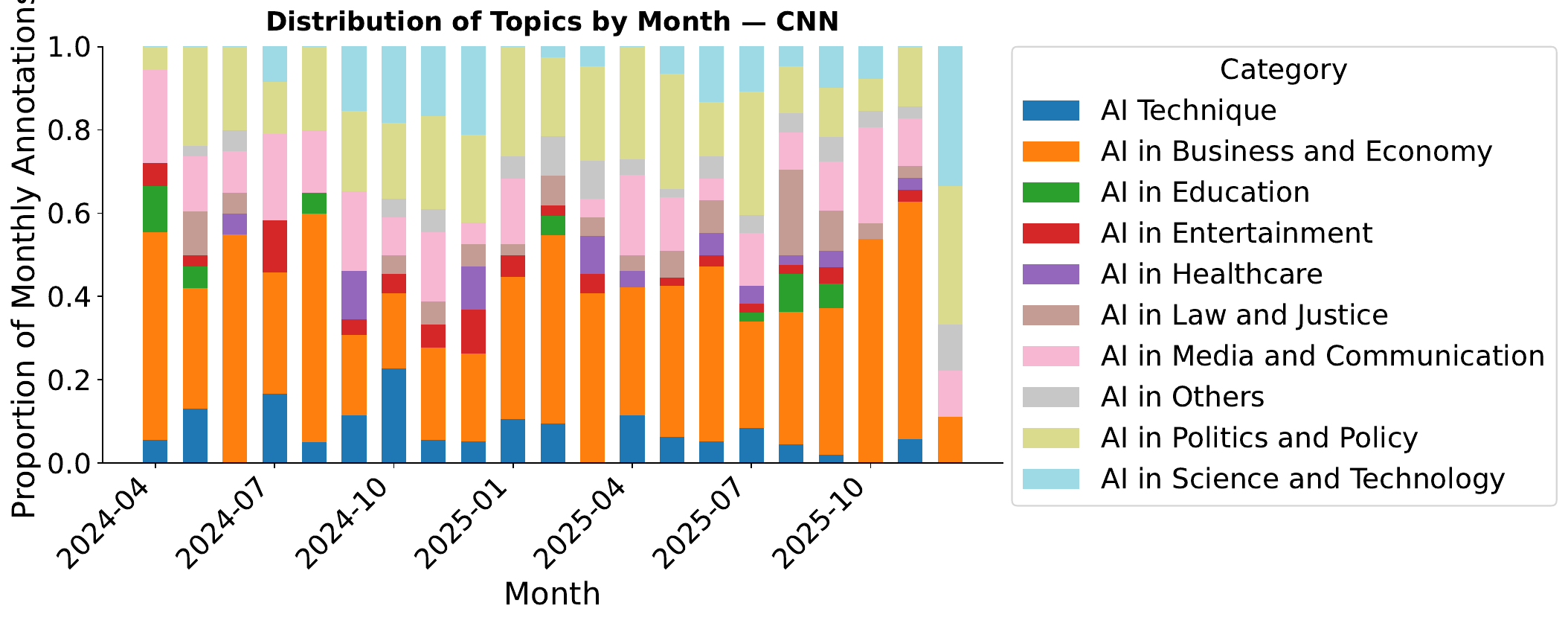}
    \hfill%
    \includegraphics[width=0.48\textwidth]{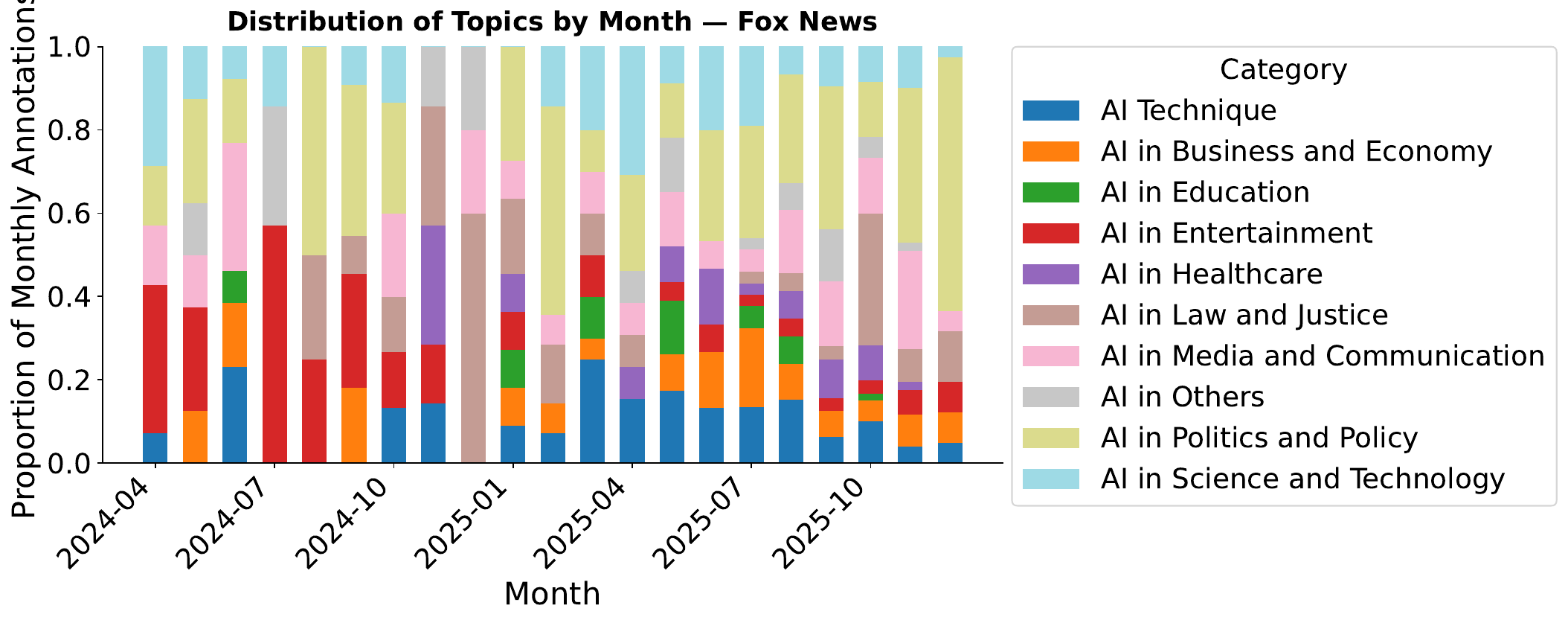}%
    \caption{Comparison of Topics (CNN \& Fox News).}
    \label{fig:topics-political}
\end{figure*}

\begin{figure*}[t]
    \centering
    \includegraphics[width=0.48\textwidth]{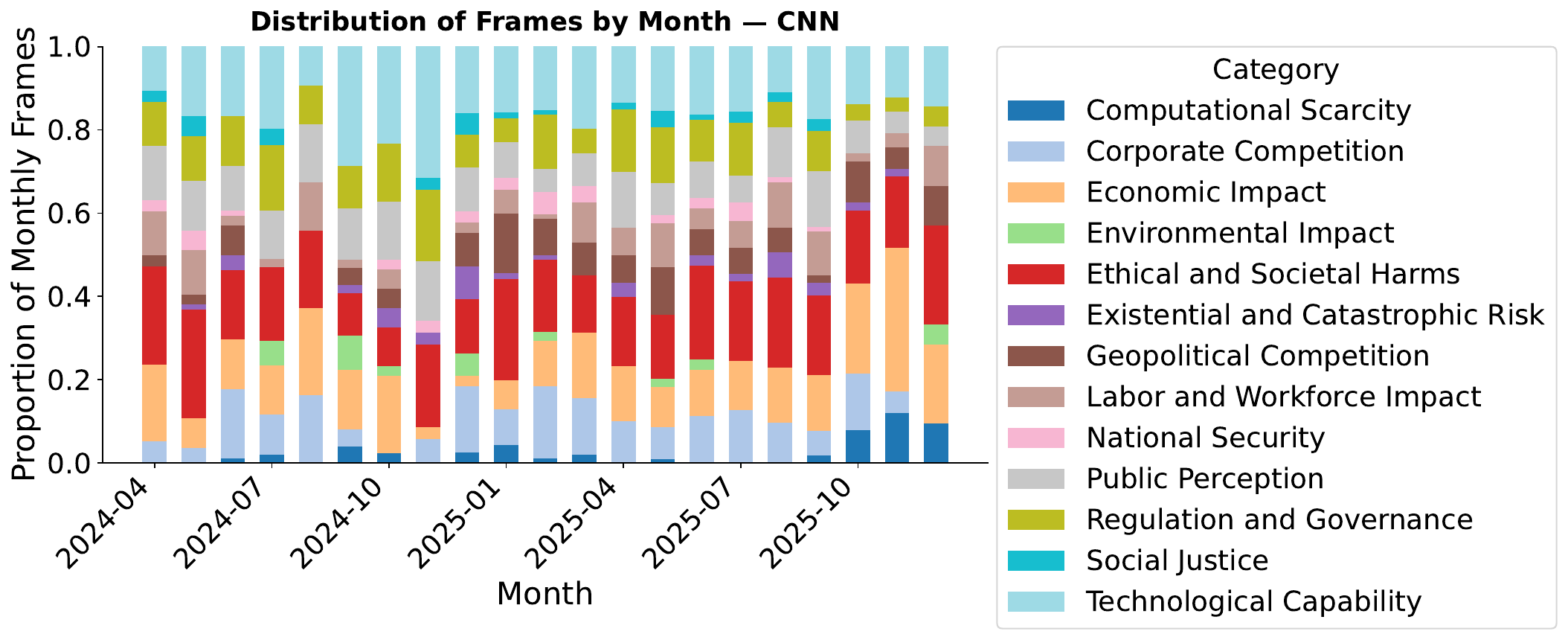}
    \hfill%
    \includegraphics[width=0.48\textwidth]{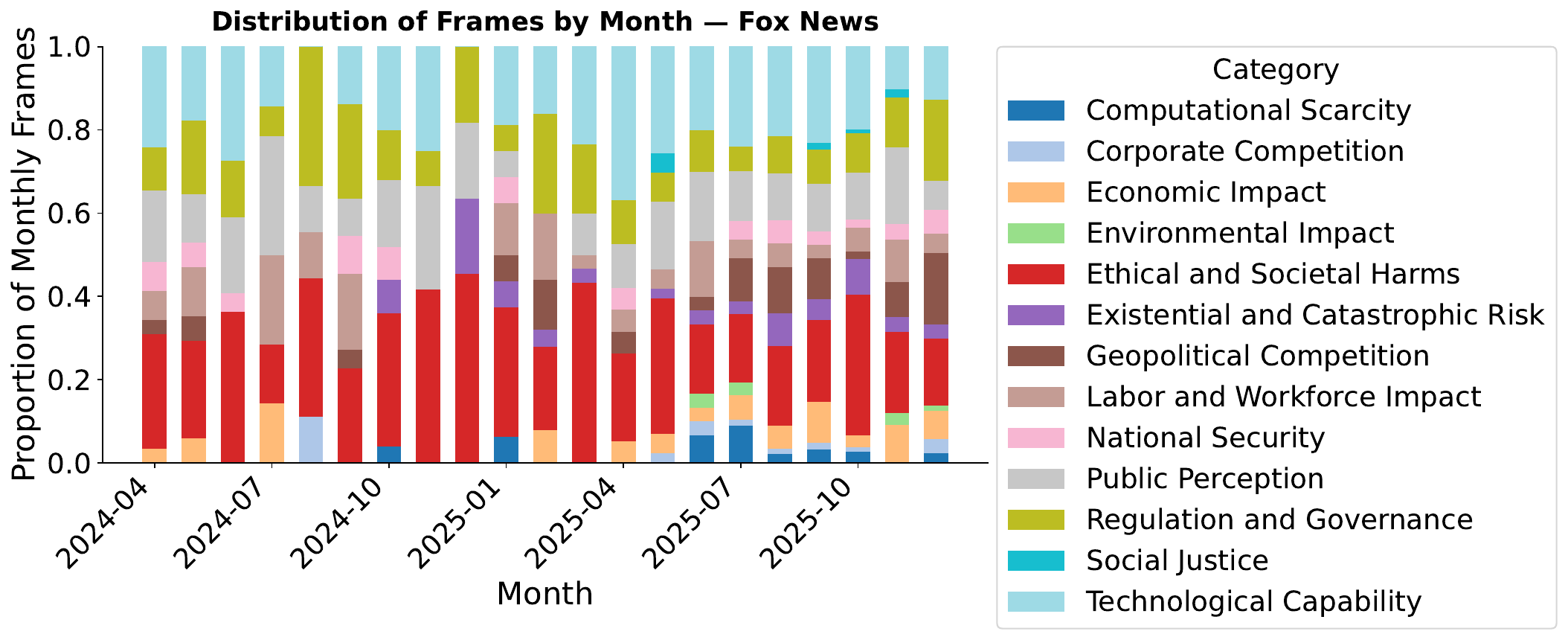}%
    \caption{Comparison of Frames (CNN \& Fox News).}
    \label{fig:topics-political}
\end{figure*}

\begin{figure*}[t]
    \centering
    \includegraphics[width=0.48\textwidth]{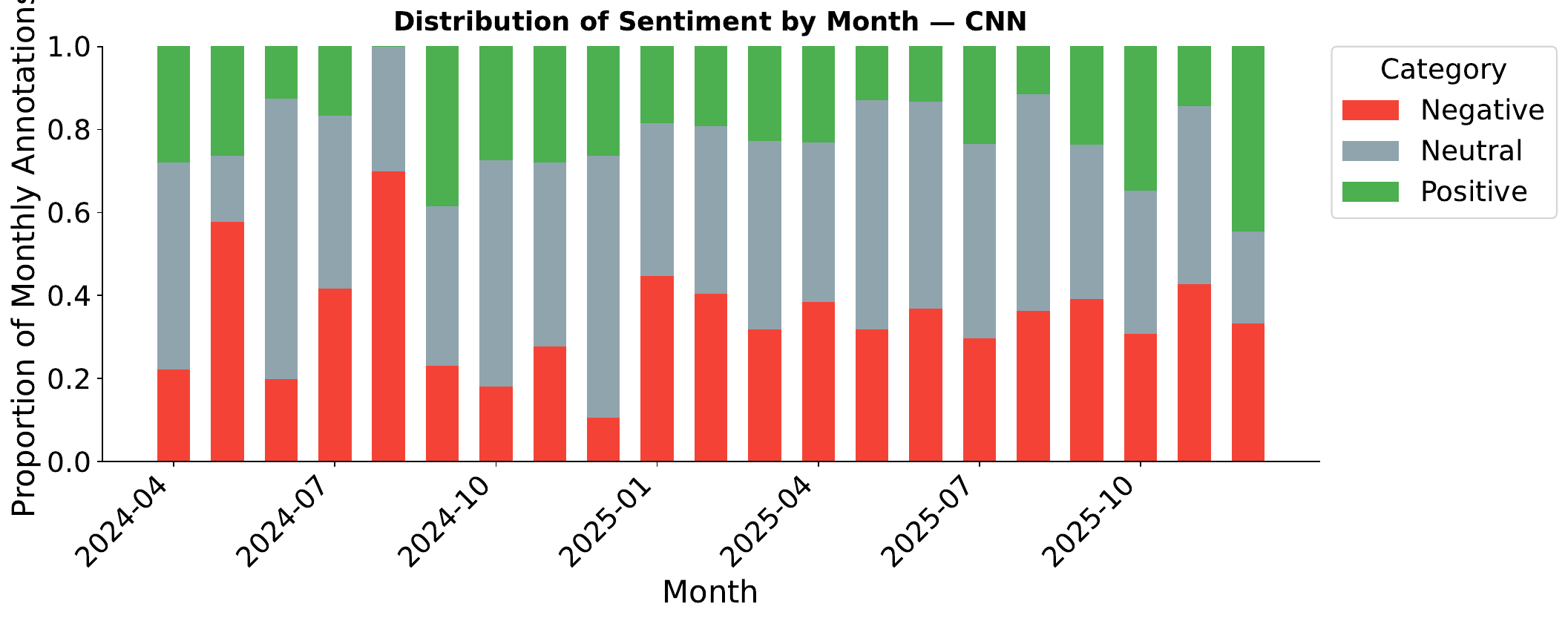}
    \hfill%
    \includegraphics[width=0.48\textwidth]{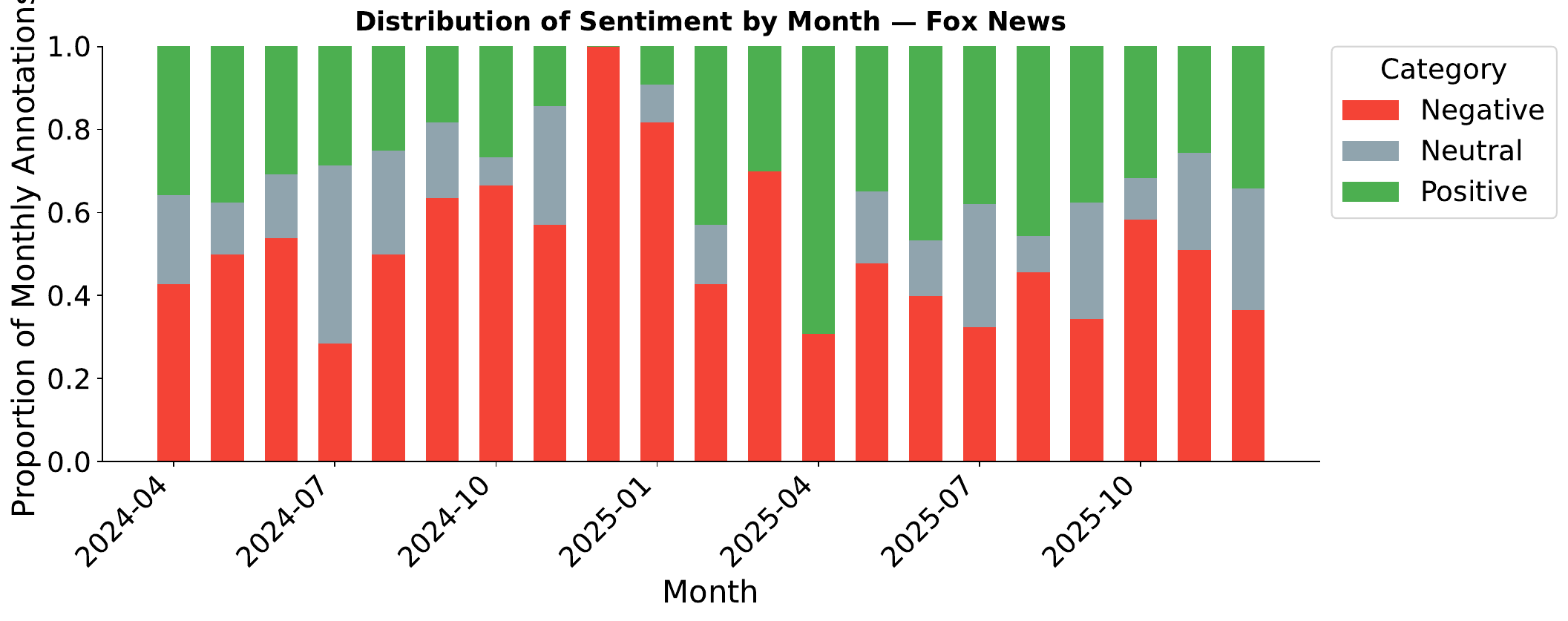}%
    \caption{Comparison of Sentiment (CNN \& Fox News).}
    \label{fig:topics-political}
\end{figure*}

\section{Libraries}
\label{app:libaries}
We used the following libraries for evaluation:
\begin{enumerate}
\item scikit-learn \citep{pedregosa2011scikit} for accuracy, precision, recall, f1, hamming loss, LRAP, and Cohen's Kappa
\item NLTK \citep{bird2006nltk} for Krippendorff's Alpha
\end{enumerate}

\section{Instruction to Annotators}
\label{app:instruction}
Annotators were presented with an IRB approved electronic study information page and were required to consent before starting the annotation process.

The following instruction was provided to the annotators, along with the topic and frame definitions from \autoref{tab:ai_topics_frames}:
\begin{lstlisting}
You will be presented with a news article discussing artificial intelligence.  You will be tasked with labeling the topic, frames, and sentiment of the article.

Topics are what the article is about, whereas frames are how the content in the article is discussed. The sentiment denotes if the author is describing AI positively, neutrally, or negatively.  You will be asked to provide the following:

Denote the main topic present in the article (you may only choose one)

Indicate any frames that are discussed in the article (you may choose as many as you would like, but try to be concise)

Choose the overall sentiment of the article (you may only choose one)
\end{lstlisting}

\section{Prompts}
\label{app:prompts}

\subsection{Joint Classification Prompt}
\label{app:joint-prompt}
\noindent
\begin{lstlisting}
"""Your task is to read a given article about AI and assign a topic, frames, and sentiment based on the definitions below.  Keep your response concise, using only the categories provided without explanation.

Topic Definitions (choose one)

- AI Technique – Techniques and methods used in AI, such as machine learning algorithms, neural networks, and natural language processing

- AI in Science and Technology – Applications of AI in scientific research, technological development, and innovation

- AI in Business and Economy – The role of AI in transforming business practices, economic models, and market dynamics.

- AI in Politics and Policy – The use of AI in making policy decisions and shaping political discourse.

- AI in Entertainment – The influence of AI on the entertainment industry, including content creation and distribution

- AI in Education – The role of AI in transforming educational practices, learning experiences, and access to knowledge

- AI in Healthcare – Applications of AI in medical research, diagnostics, treatment, and patient care.

- AI in Law and Justice – The use of AI within legal and judicial contexts (e.g., policing, courts, legal decision-making) and legal challenges involving AI, including lawsuits, copyright disputes, liability claims, and regulatory actions.

- AI in Media and Communication – The role of AI in journalism, content generation (e.g., deepfakes), social media, as well as use of AI for daily communication (e.g. companion bots).

- AI in Others – Other domains where AI is applied or discussed.


Frame Definitions (choose any that apply, but try to be concise)

- Technological Capability – Technological aspects of AI, such as its capabilities, features, advancements in the field or lack thereof.  

- Economic Impact – The effects on economic factors, including productivity, growth, and market dynamics.

- Labor and Workforce Impact – Effects of AI on jobs, including displacement, creation of new roles, and workforce re-skilling.

- Ethical and Societal Harms – Risks and challenges related to bias, fairness, privacy, accountability, and other societal implications.

- Existential and Catastrophic Risk – Dangers of AI related to long-term, large-scale threats, including loss of human control.

- Geopolitical Competition – Competition between countries for AI leadership and influence.

- Corporate Competition – Competition among companies to develop, adopt, and deploy AI technologies.

- Regulation and Governance – The need for AI to be controlled or regulated by governments or other institutions.

- Public Perception – Public opinion, attitudes, or acceptance of AI.

- National Security – Use of AI in military, defense, and national security contexts, including autonomous weapons and surveillance.

- Environmental Impact – The effect of AI on the natural environment, including energy consumption and carbon footprint.

- Social Justice – The role of AI in either exacerbating or mitigating social inequalities and its impact on marginalized communities.

- Computational Scarcity – Constraints related to limited computational resources required for developing and deploying AI systems, resulting inequalities in who can build, scale, and benefit from advanced AI technologies.


Sentiment (choose one)

- Positive – AI is portrayed favorably  
- Neutral – Balanced or purely descriptive  
- Negative – AI is portrayed critically or with concern  


Output Format

Topic: <one topic>

Frames: <comma-separated list of frames>

Sentiment: <one sentiment>"""
\end{lstlisting}

\subsection{Topic Prompt}
\label{app:topic-prompt}
\noindent
\begin{lstlisting}
"""Your task is to read a given article about AI and assign a topic based on the definitions below.  Keep your response concise, using only the categories provided without explanation.

Topic Definitions (choose one)

- AI Technique – Techniques and methods used in AI, such as machine learning algorithms, neural networks, and natural language processing.
- AI in Science and Technology – Applications of AI in scientific research, technological development, and innovation.
- AI in Business and Economy – The role of AI in transforming business practices, economic models, and market dynamics.
- AI in Politics and Policy – The use of AI in making policy decisions and shaping political discourse.
- AI in Entertainment – The influence of AI on the entertainment industry, including content creation and distribution. 
- AI in Education – The role of AI in transforming educational practices, learning experiences, and access to knowledge.
- AI in Healthcare – Applications of AI in medical research, diagnostics, treatment, and patient care.
- AI in Law and Justice – The use of AI within legal and judicial contexts (e.g., policing, courts, legal decision-making) and legal challenges involving AI, including lawsuits, copyright disputes, liability claims, and regulatory actions.
- AI in Media and Communication – The role of AI in journalism, content generation (e.g., deepfakes), social media, as well as use of AI for daily communication (e.g. companion bots).
- AI in Others – Other domains where AI is applied or discussed."""
\end{lstlisting}

\subsection{Frames Prompt}
\label{app:frames-prompt}
\noindent
\begin{lstlisting}
"""Your task is to read a given article about AI and assign frames based on the definitions below.  Keep your response concise, using only the categories provided without explanation.

Frame Definitions (choose any that apply, but try to be concise)

- Technological Capability – Technological aspects of AI, such as its capabilities, features, advancements in the field or lack thereof.  
- Economic Impact – The effects on economic factors, including productivity, growth, and market dynamics.
- Labor and Workforce Impact – Effects of AI on jobs, including displacement, creation of new roles, and workforce re-skilling.
- Ethical and Societal Harms – Risks and challenges related to bias, fairness, privacy, accountability, and other societal implications.
- Existential and Catastrophic Risk – Dangers of AI related to long-term, large-scale threats, including loss of human control.
- Geopolitical Competition – Competition between countries for AI leadership and influence.
- Corporate Competition – Competition among companies to develop, adopt, and deploy AI technologies. 
- Regulation and Governance – The need for AI to be controlled or regulated by governments or other institutions.
- Public Perception – Public opinion, attitudes, or acceptance of AI.
- National Security – Use of AI in military, defense, and national security contexts, including autonomous weapons and surveillance.
- Environmental Impact – The effect of AI on the natural environment, including energy consumption and carbon footprint.
- Social Justice – The role of AI in either exacerbating or mitigating social inequalities and its impact on marginalized communities
- Computational Scarcity – Constraints related to limited computational resources required for developing and deploying AI systems, resulting inequalities in who can build, scale, and benefit from advanced AI technologies."""
\end{lstlisting}

\subsection{Sentiment Prompt}
\label{app:sentiment-prompt}
\noindent
\begin{lstlisting}
"""Your task is to read a given article about AI and assign the sentiment based on the definitions below.  Keep your response concise, using only the categories provided without explanation.
- Positive – AI is portrayed favorably  
- Neutral – Balanced or purely descriptive  
- Negative – AI is portrayed critically or with concern  """
\end{lstlisting}

\subsection{Chain of Thought Prompt}
\label{app:cot-prompt}
\noindent
\begin{lstlisting}
"""Your task is to read a given article about AI and assign a topic, frames, and sentiment based on the definitions below. You should discuss your reasoning first, and then provide a final decision. Denote your final decision concisely without explanation with MODEL OUTPUT: followed by your response.  Do not include your thoughts in your final answer.

Topic Definitions (choose one)

- AI Technique – Techniques and methods used in AI, such as machine learning algorithms, neural networks, and natural language processing

- AI in Science and Technology – Applications of AI in scientific research, technological development, and innovation

- AI in Business and Economy – The role of AI in transforming business practices, economic models, and market dynamics.

- AI in Politics and Policy – The use of AI in making policy decisions and shaping political discourse.

- AI in Entertainment – The influence of AI on the entertainment industry, including content creation and distribution

- AI in Education – The role of AI in transforming educational practices, learning experiences, and access to knowledge

- AI in Healthcare – Applications of AI in medical research, diagnostics, treatment, and patient care.

- AI in Law and Justice – The use of AI within legal and judicial contexts (e.g., policing, courts, legal decision-making) and legal challenges involving AI, including lawsuits, copyright disputes, liability claims, and regulatory actions.

- AI in Media and Communication – The role of AI in journalism, content generation (e.g., deepfakes), social media, as well as use of AI for daily communication (e.g. companion bots).

- AI in Others – Other domains where AI is applied or discussed.


Frame Definitions (choose any that apply, but try to be concise)

- Technological Capability – Technological aspects of AI, such as its capabilities, features, advancements in the field or lack thereof.  

- Economic Impact – The effects on economic factors, including productivity, growth, and market dynamics.

- Labor and Workforce Impact – Effects of AI on jobs, including displacement, creation of new roles, and workforce re-skilling.

- Ethical and Societal Harms – Risks and challenges related to bias, fairness, privacy, accountability, and other societal implications.

- Existential and Catastrophic Risk – Dangers of AI related to long-term, large-scale threats, including loss of human control.

- Geopolitical Competition – Competition between countries for AI leadership and influence.

- Corporate Competition – Competition among companies to develop, adopt, and deploy AI technologies.

- Regulation and Governance – The need for AI to be controlled or regulated by governments or other institutions.

- Public Perception – Public opinion, attitudes, or acceptance of AI.

- National Security – Use of AI in military, defense, and national security contexts, including autonomous weapons and surveillance.

- Environmental Impact – The effect of AI on the natural environment, including energy consumption and carbon footprint.

- Social Justice – The role of AI in either exacerbating or mitigating social inequalities and its impact on marginalized communities.

- Computational Scarcity – Constraints related to limited computational resources required for developing and deploying AI systems, resulting inequalities in who can build, scale, and benefit from advanced AI technologies.


Sentiment (choose one)

- Positive – AI is portrayed favorably  
- Neutral – Balanced or purely descriptive  
- Negative – AI is portrayed critically or with concern  


Output Format

Topic: <one topic>

Frames: <comma-separated list of frames>

Sentiment: <one sentiment>"""

\end{lstlisting}

\subsection{Fine-Tuning Instructions}
\label{app:ft-prompt}
\noindent
\label{app:ft-instructinos}
\begin{lstlisting}
    ### Instruction": "Your task is to read a given article about AI and assign a topic, frames, and sentiment. Keep your response concise.  You may choose multiple frames, but only one topic and one sentiment.",
    ### Input" {article}: 
    ### Output: {labels}"

\end{lstlisting}

\section{Dataset Statistics}
We provide some additional statistics on our datasets including article length distribution by news outlet (\autoref{tab:article_length}), distribution of frames per article (\autoref{tab:frames_per_article}), and topic and frame distributions be news outlet (\autoref{tab:topic_by_outlet}, \autoref{tab:frames_by_outlet}).

\label{app:dataset_stats}
\FloatBarrier
\begin{table}[t]
\centering
\small
\begin{tabular}{@{}ll@{}}
\toprule
\textbf{Hyperparameter} & \textbf{Values Explored} \\
\midrule
Learning rate & 1e-4, 3e-4, 5e-4 \\
Batch size & 4, 8, 16 \\
LoRA rank ($r$) & 8, 16, 32 \\
LoRA alpha ($\alpha$) & 16, 32, 64 \\
\bottomrule
\end{tabular}
\caption{Hyperparameter configurations explored during LoRA fine-tuning.}
\label{tab:lora_hyperparameters}
\end{table}

\begin{table*}[t]
\centering
\small
\setlength{\tabcolsep}{5pt}
\begin{tabular}{lrrrr}
\toprule
\textbf{Outlet} & \textbf{Min} & \textbf{Max} &
\textbf{Mean} & \textbf{Median} \\
\midrule
Overall & 32 & 6168 & 928.5 & 820.0 \\
CNN (n=452) & 70 & 6168 & 1037.2 & 808.5 \\
Fox News (n=304) & 32 & 2228 & 955.5 & 903.5 \\
New York Times (n=720) & 194 & 3702 & 1025.8 & 959.5 \\
Wall Street Journal (n=531) & 150 & 2185 & 688.6 & 637.0 \\
\bottomrule
\end{tabular}
\caption{Article length distribution (word count) overall and by news outlet.}
\label{tab:article_length}
\end{table*}

\begin{table}[t]
\centering
\small
\begin{tabular}{lr}
\toprule
\multicolumn{2}{c}{\textbf{Frames per Article}} \\
\midrule
Min & 1 \\
Max & 5 \\
Mean & 1.9 \\
Median & 2.0 \\
\midrule
\textbf{Number of Frames} & \textbf{Articles (\%)} \\
\midrule
1 & 741 (36.9\%) \\
2 & 789 (39.3\%) \\
3 & 384 (19.1\%) \\
4 & 80 (4.0\%) \\
5 & 13 (0.6\%) \\
\bottomrule
\end{tabular}
\caption{Distribution of frames per article.}
\label{tab:frames_per_article}
\end{table}

\begin{table*}[t]
\centering
\small
\setlength{\tabcolsep}{4pt}
\begin{tabular}{lrrrr}
\toprule
\textbf{Topic} & \textbf{CNN} & \textbf{Fox News} &
\textbf{NYT} & \textbf{WSJ} \\
\midrule
AI Technique & 33 (7.3\%) & 35 (11.5\%) & 103 (14.3\%) & 38 (7.2\%) \\
AI in Business and Economy & 177 (39.2\%) & 28 (9.2\%) & 245 (34.0\%) & 347 (65.3\%) \\
AI in Education & 10 (2.2\%) & 7 (2.3\%) & 29 (4.0\%) & 8 (1.5\%) \\
AI in Entertainment & 18 (4.0\%) & 25 (8.2\%) & 24 (3.3\%) & 7 (1.3\%) \\
AI in Healthcare & 13 (2.9\%) & 15 (4.9\%) & 6 (0.8\%) & 7 (1.3\%) \\
AI in Law and Justice & 24 (5.3\%) & 31 (10.2\%) & 39 (5.4\%) & 17 (3.2\%) \\
AI in Media and Communication & 50 (11.1\%) & 36 (11.8\%) & 59 (8.2\%) & 26 (4.9\%) \\
AI in Others & 15 (3.3\%) & 14 (4.6\%) & 30 (4.2\%) & 5 (0.9\%) \\
AI in Politics and Policy & 86 (19.0\%) & 79 (26.0\%) & 155 (21.5\%) & 50 (9.4\%) \\
AI in Science and Technology & 26 (5.8\%) & 34 (11.2\%) & 30 (4.2\%) & 26 (4.9\%) \\
\bottomrule
\end{tabular}
\caption{Topic distribution by news outlet.}
\label{tab:topic_by_outlet}
\end{table*}

\begin{table*}[t]
\centering
\small
\setlength{\tabcolsep}{4pt}
\begin{tabular}{lrrrr}
\toprule
\textbf{Frame} & \textbf{CNN} & \textbf{Fox News} &
\textbf{NYT} & \textbf{WSJ} \\
\midrule
Computational Scarcity & 16 (1.8\%) & 14 (2.6\%) & 30 (2.1\%) & 31 (3.2\%) \\
Corporate Competition & 84 (9.5\%) & 4 (0.7\%) & 140 (9.6\%) & 151 (15.6\%) \\
Economic Impact & 118 (13.3\%) & 22 (4.1\%) & 210 (14.4\%) & 266 (27.5\%) \\
Environmental Impact & 13 (1.5\%) & 3 (0.6\%) & 19 (1.3\%) & 8 (0.8\%) \\
Ethical \& Societal Harms & 166 (18.7\%) & 137 (25.3\%) & 232 (15.9\%) & 71 (7.3\%) \\
Existential \& Catastrophic Risk & 20 (2.3\%) & 23 (4.2\%) & 39 (2.7\%) & 12 (1.2\%) \\
Geopolitical Competition & 54 (6.1\%) & 34 (6.3\%) & 97 (6.6\%) & 48 (5.0\%) \\
Labor \& Workforce Impact & 58 (6.5\%) & 39 (7.2\%) & 92 (6.3\%) & 86 (8.9\%) \\
National Security & 19 (2.1\%) & 24 (4.4\%) & 58 (4.0\%) & 15 (1.6\%) \\
Public Perception & 90 (10.2\%) & 64 (11.8\%) & 120 (8.2\%) & 35 (3.6\%) \\
Regulation \& Governance & 83 (9.4\%) & 66 (12.2\%) & 170 (11.6\%) & 71 (7.3\%) \\
Social Justice & 19 (2.1\%) & 4 (0.7\%) & 20 (1.4\%) & 1 (0.1\%) \\
Technological Capability & 146 (16.5\%) & 108 (19.9\%) & 235 (16.1\%) & 171 (17.7\%) \\
\bottomrule
\end{tabular}
\caption{Frame distribution by news outlet.}
\label{tab:frames_by_outlet}
\end{table*}

\section{Experimental Setup}
\label{app:exp-setup}
As the data annotation on each news article contains three label sets (topic, frame, and sentiment), and each article may contain multiple frames, the prediction on all three facets is essentially a multi-task multi-label classification.

\paragraph{Zero-Shot Prompting}
We constructed three prompt templates for use in the zero-shot setting -- one for each facet of the typology (per-facet); the model predicts all facets concurrently (joint); and chain-of-thought reasoning (CoT). The specific prompt templates can be found in \autoref{app:prompts}.  The per-facet prompt template is used to evaluate the model's ability to predict each facet independently, while the joint prompt template is used to evaluate the model's ability to predict all facets concurrently.  The CoT prompt template is used to evaluate the model's ability to reason through the task and provide a rationale for its predictions.
% Note that, while few-shot learning is a valuable prompting strategy for LLMs in news framing detection \citep{pastorino_decoding}, we were unable to test this strategy due to the long form nature of the input (instructions, definitions, and articles) given the context constraints of the models. 

In the experiments, we evaluated the following LLMs in the zero-shot setting: Llama 3 8B \citep{llama3}; Llama 4 Scout 109B with 17B active parameters \citep{llama4_2026}; Gemma 4 8B \citep{gemma4_2026}; Qwen 3.6 35B \citep{qwen36_2026}, and GPT 5.5 \citep{gpt55_2026}.
We ran the models using Ollama \citep{ollama_github_2026} with one A100 GPU\footnote{We used the default 4-bit quantization setting in Ollama to save memory usage.} and queried GPT-5.5 through OpenAI's API. We use the default configurations in Ollama listed in \autoref{tab:ollama_parameters}.

\begin{table}[ht]
\centering
\small
\begin{tabular}{lccc}
\toprule
\textbf{Model} & \textbf{Temperature} & \textbf{Top-p} & \textbf{Top-k} \\
\midrule
Gemma 4  & 1.0 & 0.95 & 64 \\
Qwen 3.6 & 1.0 & 0.95 & 20 \\
Llama 3  & 0.8 & 0.90 & 40 \\
Llama 4  & 0.8 & 0.90 & 40 \\
\bottomrule
\end{tabular}
\caption{Decoding parameters for the evaluated Ollama models.}
\label{tab:ollama_parameters}
\end{table}

\paragraph{Fine-Tuning LLMs}
To understand how well the models can perform when trained on our dataset, we fine-tuned the Llama 3 and Gemma 4 models to compare with their zero-shot baselines.  We also evaluated RoBERTa \citep{roberta} in two architectures: a shared encoder for all facets and an individual encoder for each facet.

We partitioned the data into train/validation/test splits with 1,123 data points in the training set, 281 data points in the validation set, and 603 in the test set.

The Llama 3 and Gemma 4 models were fine-tuned using the Low-Rank Adaption (LoRA) algorithm \citep{lora} with one A100 GPU. We performed a small-scale hyper-parameter search, a full list of values explored can be seen in \autoref{tab:lora_hyperparameters} in the Appendix.  We used the following hyper-parameters for Gemma 4: \textsc{learning rate = 5e-4}, \textsc{epoch = 6}, \textsc{rank = 16}, \textsc{alpha = 32}.  We used the following hyper-parameters for Llama 3: \textsc{learning rate = 3e-4}, \textsc{epoch = 3}, \textsc{rank = 32}, \textsc{alpha = 64}.  The best checkpoint was selected based on the validation set performance.
Generation for the zero-shot baselines was run on the test set of the training split.
Experiments with RoBERTa were run using two distinct architectures: 
\begin{itemize}
\itemsep -0.3em
\item RoBERTa with an individual encoder and classification head for each task (Single Classifier)
\item RoBERTa with a shared encoder and classification heads for each task (Shared Encoder)
\end{itemize}
Each RoBERTa classifier was trained using NVIDIA GeForce RTX 2080.

\paragraph{Evaluation Metrics}
We evaluate the performance on the topic, sentiment, and frame facets using  accuracy (Acc), macro-averaged precision (P), recall (R), and $F_1$ scores.  We utilize additional evaluation metrics for the frame facet through Hamming loss (HL) and Label Ranking Average Precision (LRAP).  Hamming loss calculates the fraction of labels that are incorrectly predicted, making a score closer to zero more favorable.  LRAP measures how accurately the model ranks the predicted labels compared to the ground truth labels, making a score closer to 1 more favorable.  

For calculating accuracy, precision, recall, and F1 for the frames, hallucinated frames were discarded and the metrics were calculated on the subset of outputs that matched the valid labels in the label set.  For multi-label classification, we use exact match to calculate the prediction accuracy.

\FloatBarrier
\end{document}